\documentclass[letterpaper]{article} 
\usepackage{aaai2027}  
\usepackage[hyphens]{url}  
\usepackage{graphicx} 
\usepackage{natbib}  
\usepackage{caption} 
\usepackage{algorithm}
\usepackage{algorithmic}

\usepackage{newfloat}
\usepackage{listings}
\DeclareCaptionStyle{ruled}{labelfont=normalfont,labelsep=colon,strut=off} 
\floatstyle{ruled}
\newfloat{listing}{tb}{lst}{}
\floatname{listing}{Listing}

\usepackage{booktabs}
\usepackage{amssymb}

\newcommand{\sd}[1]{\ensuremath{\mbox{\small$\pm#1$}}}  
\newcommand{\esc}[1]{\ensuremath{^{\mbox{\small$\uparrow#1$}}}}  

\newcommand{\method}{OrbitA}

\title{Orbit-Averaged Gradients for Neuro-Symbolic Learning under Reward Symmetry}
\author{Fernando Zhapa-Camacho, Robert Hoehndorf}
\affiliations{
    King Abdullah University of Science and Technology (KAUST)\\
    Thuwal, Saudi Arabia\\
    fernando.zhapacamacho@kaust.edu.sa, robert.hoehndorf@kaust.edu.sa
}

\begin{document}

\maketitle

\begin{abstract}
We study neuro-symbolic learning with a neural perceptor, a fixed symbolic program, and task labels as
the only training supervision. Sampled concept assignments approximate label-likelihood gradients when summing over all assignments
is intractable. When relabeling concept values leaves the symbolic
program's answer unchanged, we can reuse that answer across the relabelings. These relabelings connect
concept assignments into an orbit. \method{} averages their scores, the gradients of their log
probabilities, with model-probability weights. Exact averaging is a Rao--Blackwellization: conditioning
on the orbit preserves the expected reward-weighted score and removes its within-orbit variance.
The average requires no additional program evaluations; we machine-check these exact properties in
Lean~4. The practical estimator approximates this average with $M$ sampled relabelings. For a fixed
sampled assignment, it can be biased at finite $M$ and is consistent as $M$ grows.  On Hamiltonicity, whose reward is decided by an NP-complete solver call,
\method{} reaches $0.88$ and $0.93$ accuracy with $16\times$ and $4\times$ fewer solver calls,
respectively, versus $0.80$ for the leave-one-out sampling baseline (RLOO).
 On ten-vertex connectivity, it escapes (exceeds $0.7$ test accuracy) on
$16$ of $16$ seeds using $K=16$ sampled assignments per input and update, versus RLOO's $10$ at $K=256$. On four-hop reachability,
 it escapes on $15$ of $16$ seeds at $K=64$, while the baselines escape on at most $2$ through $K=256$. Controls show that a large
symmetry group alone does not ensure a learning advantage.
\end{abstract}
\begin{links}
  \def\UrlBreakPenalty{0}
  \def\UrlBigBreakPenalty{0}
  \link{Code}{https://github.com/bio-ontology-research-group/orbita}
\end{links}

\section{Introduction}
Neuro-symbolic (NeSy) AI includes several ways to combine neural models with symbolic knowledge.
We study a probabilistic setting in which a neural perceptor predicts discrete latent concepts and a fixed
symbolic program maps their assignments to a task label \citep{deepproblog}. We train the perceptor using
task labels alone. When summing over all concept assignments is intractable, score-function (REINFORCE)
estimators approximate label-likelihood gradients from sampled assignments. We take the
leave-one-out baseline (RLOO) as our reference \citep{kool_rloo, indecater}, and the
discrete-diffusion learner NeSyDM \citep{nesydm} as a recent member of this family.

Task labels can be compatible with several concept assignments. This ambiguity permits
\emph{reasoning shortcuts}: learned concept predictions that explain the labels without recovering
the intended concepts \citep{marconato_rs}. We take a
symmetry view of this regime \citep{rs_constraints}: the label, and so the reward, is invariant under a
group $G$ that relabels the concept values. This symmetry between assignments is distinct from the concept
\emph{dependence} that learners such as NeSyDM \citep{nesydm} model. Scores (log-probability gradients) can differ between assignments related by $G$, adding within-orbit
variation to the sampled gradient. We study how reducing this variation affects learning at finite sampling budgets.

We present \method{}, which averages the score of a sampled assignment over relabelings from a
supplied reward-preserving group $G$. Exact model-probability-weighted averaging is a Rao--Blackwellization:
replacing an estimator by its conditional expectation preserves its mean and does not increase its
variance. For the reward-gradient estimator, it removes within-orbit variation without additional
program evaluations. Training substitutes a sampled orbit score into a finite-$K$ RLOO/NLL update.
We bound the orbit-score approximation error and test on controlled tasks when the practical estimator
helps learning.

\section{Background}
\label{sec:background}

\paragraph{Learning setting.} We consider inputs $x=(x_1,\dots,x_n)$ formed from tuples of items (for
example, $n$ MNIST images). A neural perception model predicts a latent concept $w_i$ for each item $x_i$, giving a
\emph{concept assignment} $w=(w_1,\dots,w_n)\in\mathcal{W}$ distributed as $p_\theta(w\mid x)$; a fixed
program $\varphi:\mathcal{W}\to\mathcal{Y}$ maps it to a label. The task label $y$ provides the only
training supervision. A concept assignment is also called a \emph{world}; it satisfies the task label when
$\varphi(w)=y$. Several worlds may satisfy the same label, leaving the concepts
underdetermined. The learner maximizes the marginal log-likelihood
$\log p_\theta(y\mid x)=\log\sum_{w} p_\theta(w\mid x)\,\mathbf{1}[\varphi(w)=y]$ \citep{deepproblog}.

\paragraph{The sampling estimator.} Exact marginalization over $w$ is \#P-hard in general
\citep{valiant1979}. We study score-function estimators as an alternative when this sum is intractable.
The score-function (REINFORCE) estimator draws $w^{(1)},\dots,w^{(K)}\sim p_\theta(\cdot\mid x)$ and weights each sample's score
$\nabla_\theta\log p_\theta(w^{(k)}\mid x)$ by its reward, using a leave-one-out baseline (RLOO) to reduce
variance \citep{kool_rloo}. Two refinements define our other baselines: IndeCateR \citep{indecater} lowers
the variance further by summing over each concept in turn, and NeSyDM \citep{nesydm} wraps the estimator in
a discrete-diffusion perception model. We study how reward symmetry affects these sampled estimators.

\paragraph{Reward symmetry.} A symmetry can relate assignments that produce the same task label. Write the per-sample reward $r(w)=\mathbf{1}[\varphi(w)=y]$; a group $G$ of value relabelings
acts on concept assignments $\mathcal{W}$ with $\varphi(g\cdot w)=\varphi(w)$ for every $g\in G$ and $w\in\mathcal{W}$ \citep{rs_constraints}:
the label, and therefore the reward, is constant along each orbit $\{g\cdot w: g\in G\}$. The orbit
size measures how many worlds the label cannot separate; orbits can be smaller than $|G|$ when a world
leaves multiple values unused, and it is the orbit that matters (Section~\ref{sec:method}). We vary
two properties of the reward: this \emph{symmetry size} $|G|$, and its
\emph{globalness}, how much the reward couples the concepts, from a local reward decided by a few concepts
at a time to a global one, such as graph connectivity, that depends on the whole graph. A learner can
model \emph{concept dependency}, the correlations a joint perception model such as NeSyDM captures, and
remain blind to this symmetry over worlds, the axis we address.

\paragraph{$G$-invariant structure.} Reward-preserving relabelings leave the task label unchanged,
so supervision cannot distinguish assignments within an orbit. Other ambiguity can remain: a
\texttt{has-a-repeat} label says whether any digit value repeats, without identifying which positions. We report concept accuracy up to
one global relabeling as an evaluation measure, without assuming the label identifies an orbit. 
\section{Scope and contributions}
\label{sec:scope}
\paragraph{Scope.} In our setting, concept labels are unavailable, so the symbolic program connects predicted concepts to task-label supervision (Section~\ref{sec:background}).
\method{} takes a supplied reward-preserving group $G$. Our main positive results use constructed tasks,
usually with the full symmetric group $S_V$ on $V$ concept values. The $A$-terminal control uses
$S_A\times S_{V-A}$ and also tests a misspecified $S_V$ group. Broader application studies and automatic
discovery of $G$ remain future work (Section~\ref{sec:discussion}).

\paragraph{Contributions.}
\begin{itemize}
  \item \textbf{Sampling budgets on reward-symmetric tasks.} We measure task accuracy and the fraction
  of seeds that escape (test accuracy above $0.7$) across sampling budgets and symmetry groups.

  \item \textbf{Exact orbit-averaging with symbolic-evaluation reuse.} Applying the conditional-expectation
  argument to reward-preserving relabelings with model-probability weights preserves the reward-gradient
  mean and removes within-orbit variance. Relabelings reuse each sampled world's program evaluation.
  We machine-check these exact properties in Lean~4 and bound the sampled orbit-score approximation error. 

  \item \textbf{A measurable variance reduction and empirical limits.} We estimate within-orbit score
  dispersion in logit coordinates under controlled perception. On has-a-repeat, the score-function estimators reach similar accuracy at larger budgets despite
  a large group, so group size alone does not predict a learning benefit.

  \item \textbf{Smaller sampling budgets on connectivity.} Across $V\in\{6,8,10\}$, \method{} escapes on
  $14$--$16$ of $16$ seeds at $K=16$. At $V=10$, RLOO reaches $10$ escapes and IndeCateR $14$ at $K=256$;
  the difference from IndeCateR is unresolved with $16$ seeds. The $A$-terminal control varies the
  symmetry while holding the concept count fixed.

  \item \textbf{Solver-call savings on globally coupled rewards.} On Hamiltonicity, \method{} reaches
  $0.88$ accuracy versus RLOO's $0.80$ with $16\times$ fewer solver calls. At $K=64$, it escapes on
  $16$ of $16$ seeds versus RLOO's $11$ at $K=256$, with $4\times$ fewer calls.
 On reachability $L=4$, \method{} escapes on $15$ of $16$ seeds at $K=64$, while no
  baseline escapes on more than $2$ through $K=256$ (Section~\ref{sec:exp}).
\end{itemize}
\section{Theory: exact orbit-averaging}
\label{sec:theory}
Exact orbit-averaging of the reward-weighted score preserves its expectation and cannot increase its variance. We use the setup of Section~\ref{sec:background}: a finite world space
with a finite group $G$ acting on it, a strictly positive model distribution $q(w)=p_\theta(w\mid x)$,
 a score
$s(w)=\nabla_\theta\log p_\theta(w\mid x)$, and a $G$-invariant reward $r(w)=\mathbf{1}[\varphi(w)=y]$.
For a sampled world $w\sim q$, the vanilla estimator is $V(w)=r(w)\,s(w)$ and the orbit-averaged
estimator is $O(w)=r(w)\,\bar{s}(w)$, where $\bar{s}(w)$ is the belief-weighted average of $s$ over
$w$'s orbit, that is $\mathbf{E}[\,s\mid\mathrm{orbit}\,]$. Both target the exact gradient
$g^\star=\mathbf{E}_{w\sim q}[V(w)]$, the gradient of the reward's expectation $P_\theta(y\mid x)$. Training minimizes negative log-likelihood. Its RLOO gradient estimate combines leave-one-out reward
weights with sampled scores and divides by an estimated label probability, clamped at $10^{-8}$.
This finite-$K$ normalization can introduce bias. The finite-$M$ bound in Section~\ref{sec:method}
concerns orbit-score approximation; Algorithm~1 in the supplementary material specifies the training
update and its numerical safeguards.

For vector-valued scores, $\mathrm{Var}$ denotes the sum of the elementwise variances.
All norms are Euclidean.

\textbf{Proposition~1 (unbiased).} $\mathbf{E}[O]=\mathbf{E}[V]=g^\star$.

\textbf{Proposition~2 (variance reduction).} $\mathrm{Var}[O]\le\mathrm{Var}[V]$, and the gap equals the
average within-orbit variance of $rs$, which is non-negative and vanishes on orbits the reward rejects
($r{=}0$), since $r$ is constant on each orbit.

\textbf{Proposition~3 (closer to the exact gradient).} $\mathbf{E}\,\|O-g^\star\|^2\le
\mathbf{E}\,\|V-g^\star\|^2$, the two differing by exactly the average within-orbit variance of $rs$.

\textbf{Proposition~4 (reward-evaluation cost independent of $M$).} Orbit-averaging over $M$
relabelings needs no additional evaluations of the program $\varphi$. Because $\varphi$ is $G$-invariant,
it is constant on each orbit, so the $M$ relabelings of a sampled world share its single reward value.
Over $K$ sampled worlds, orbit-averaging evaluates $\varphi$ at most $K$ times, independent of $M$, whereas
a naive orbit-averaging that re-evaluates $\varphi$ on each of the $M$ relabelings uses $MK$; when
$\varphi$ is expensive it is therefore not equivalent to enlarging the sample budget. Together, Propositions~2 and~4 show that exact orbit averaging reduces the reward-gradient variance
by its within-orbit component without additional program evaluations. How this reduction compares to spending
the same wall-clock on more sampled worlds depends on the ratio $\mathrm{Var}[V]/\mathrm{Var}[O]$, which we
do not bound.
For a factorized perception model, $p_\theta(w\mid x)=\prod_i p_\theta(w_i\mid x_i)$, a relabeled world's
score re-indexes logits already computed. A non-factorized model can require additional neural evaluations
for each relabeling; Proposition~4 concerns program evaluations in either case (Section~\ref{sec:method}).

\begin{figure}[t]
\centering
\includegraphics[width=\columnwidth]{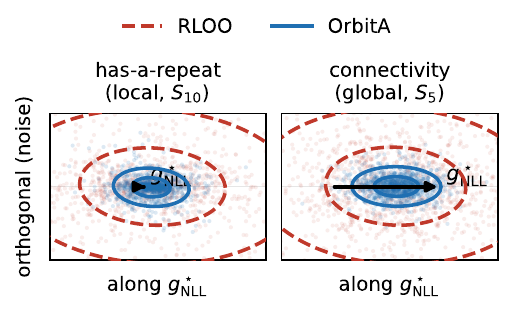}
\caption{Initial NLL/RLOO gradients: RLOO (red, dashed) and \method{} (blue, solid),
$K{=}8$, $M{=}16$. For six seeds with fixed batches, we project $200$ draws per estimator onto the
NLL-gradient reference and the leading singular direction of the orthogonal vanilla components,
normalizing by the reference norm before pooling. Arrows mark $g^\star_{\mathrm{NLL}}$;
ellipses show one and two covariance standard deviations. Left: has-a-repeat ($S_{10}$).
Seed-averaged cosine similarity to the exact NLL gradient is $0.09$ for RLOO and $0.48$ for \method{},
using separate $12$-draw mean gradients. Right: connectivity ($V{=}5$).}
\label{fig:gradflow}
\end{figure}

Proposition~2 applies Rao--Blackwellization: conditioning on the orbit removes within-orbit variance.
\citet{chendobriban} give the corresponding identity for uniform group averaging; our average uses
model-probability weights because equivalent assignments can have different probabilities. Figure~\ref{fig:gradflow} compares the finite-sample NLL/RLOO parameter gradients used in training.
In both tasks, \method{} has a smaller empirical spread in the displayed projection.
Propositions~1--3 establish mean preservation and variance reduction for exact orbit averaging of the
reward-weighted score.

Both exact reward-gradient estimators are unbiased, so Proposition~3 gives the same reduction in
mean-squared error to $g^\star$ as in variance.
 Section~\ref{sec:exp} tests its effect on learning empirically. 
\paragraph{Proofs.} The supplementary material gives written proofs of Propositions~1--4. In Lean~4 with
Mathlib, we verify scalar moment statements over $\mathbb{Q}$ for Propositions~1--3 and the reward-evaluation
count for Proposition~4, with \texttt{sorry}-free proofs under the standard axioms. The written proofs
apply to scores in $\mathbb{R}$. The mean identity holds coordinatewise; sums of elementwise variances and
squared errors give Propositions~2--3. In a scalar equality model with $K=2$, exact averaging also has a higher probability than vanilla RLOO
of exceeding $70\%$ task accuracy after sufficiently many updates, under stated initialization and
step-size conditions. The supplementary material gives this Lean-checked theorem and proof.
\section{Method: orbit-averaging}
\label{sec:method}
\method{} approximates the orbit average $\bar{s}(w)=\mathbf{E}[s\mid\mathrm{orbit}]$
(Section~\ref{sec:theory}) using $M$ sampled relabelings and substitutes the resulting score in the
RLOO update. For a fixed original world, this self-normalized approximation can be biased at finite
$M$ and is consistent as $M\to\infty$.

Concretely, for a sampled world $w$ we draw $M$ relabelings $g_1,\dots,g_M\in G$ and estimate the orbit
average of the \emph{score} (not the reward) by a self-normalized, belief-weighted mean over the relabeled
worlds, writing $w_m := g_m\!\cdot\! w$:
\begin{equation}
\widehat{s}_M(w):=\frac{\sum_{m=1}^{M} q(w_m)\,s(w_m)}{\sum_{m=1}^{M} q(w_m)},
\label{eq:orbitavg}
\end{equation}
where $q(w_m)=p_\theta(w_m\mid x)$ is the model's belief in the relabeled world. The sampled
reward-weighted score is $r(w)\widehat{s}_M(w)$. The reward is $G$-invariant, so it is constant across
the $M$ relabelings and factors out: one reward evaluation suffices.

We retain $g_1$ as the identity and draw $g_2,\dots,g_M$ independently and uniformly from $G$, with
replacement; $M{=}1$ therefore recovers vanilla RLOO. The action need not be free: a world with multiple unused values is fixed
by relabelings of those unused values, so its orbit can be much smaller than $|G|$ (a has-a-repeat world
with four distinct values has an orbit of $10!/6!=5040$, not $10!$), and it is the orbit, not $|G|$, that the
variance reduction tracks; in the denser graph tasks the orbit approaches $|G|$. The self-normalized
weighting in Equation~\ref{eq:orbitavg} handles this, since the stabilizer multiplicity of uniform draws
cancels in the ratio, so $\widehat{s}_M$ targets the belief-weighted orbit average regardless of stabilizers.
For $A$-terminal connectivity we draw from the matching subgroup $S_A\times S_{V-A}$.
Any reward-preserving subgroup retains Propositions~1--2 within its own orbits.

For each minibatch, \method{} draws $M$ relabelings and applies the same relabelings to every sampled world of every input.
We hold normalized orbit weights fixed during differentiation; Algorithm~1 in the supplementary
material specifies the complete RLOO/NLL update and numerical safeguards. 

\paragraph{Finite-$M$ approximation error.} Fix an input, model parameters and an orbit of $N$ distinct
assignments. Let $p_i$ be the positive model probabilities normalized within this orbit, $s_i$ the original
model scores, and $\mu=\sum_i p_i s_i=\bar{s}(w)$ the exact orbit score. For an anchor drawn from $p_i$
and $M-1$ independent uniform group transformations, the sampled score satisfies
\begin{equation}
\mathbf{E}\|\widehat{s}_M-\mu\|^2\le C/M,
\qquad C=2A+2R^2(B-1),
\label{eq:finiteM}
\end{equation}
where $A=N\sum_i p_i^2\|s_i-\mu\|^2$ measures probability-weighted score spread,
$B=N\sum_i p_i^2$ measures probability concentration, and $R=\max_i\|s_i-\mu\|$ is the largest score
deviation from the mean. The expectation averages the anchor and transformations, using the same exact
model probabilities for sampling and weighting. The supplementary material gives the full statement and
proof of this Lean-checked orbit-score bound. Its assumptions exclude active probability clipping and
the full finite-$K$ NLL update.

The estimator budgets are the number of sampled worlds $K$ and the number of relabelings $M$.
Increasing $K$ samples new rewards; increasing $M$ refines the score average for those worlds.
 The
relabelings reuse the base RLOO step's $K$ program evaluations per input (Proposition~4) and add
relabeling and score computations. For the factorized perception model, we compute relabeled world
probabilities from the same network outputs, without additional network forward passes. In a
nonfactorized model, evaluating these beliefs can require additional model-dependent work.

\section{Experiments}
\label{sec:exp}
\paragraph{Setup.} We report task accuracy and the fraction of $16$ seeds that escape, defined as test
accuracy $>0.7$; thresholds in $[0.6,0.8]$ give the same counts. Unless stated otherwise, we match methods on $K$, the number of sampled worlds per input per update:
RLOO and \method{} use $K$ program evaluations per input, while IndeCateR uses $KnV$. More relabelings ($M$) add relabeling
and score work without additional program calls.

For the graph comparisons, we select settings at $K=16$ and hold them fixed across $K$:
\method{} searches nine configurations, while RLOO and IndeCateR each search three.
We report test accuracy at the best-validation epoch. NeSyDM connectivity runs also stop at epoch
$100$ when their best validation accuracy stays below $0.55$; later recovery remains possible.
The supplementary material details task-specific grids, NeSyDM tuning and stopping rules.

We compare RLOO and IndeCateR \citep{indecater} on the main tasks, and NeSyDM \citep{nesydm} on has-a-repeat and the connectivity
$V$-sweep. DeepProbLog \citep{deepproblog} provides an exact-inference feasibility reference. Concept accuracy up to relabeling measures
the fraction of concepts predicted correctly under the best global value-permutation (Table~\ref{tab:concept}).
\paragraph{Tasks and the two axes.} Every task is reward-symmetric, and we vary two properties of the
symmetry. The first is its \emph{size}. \textbf{has-a-repeat} reads $n{=}4$ MNIST digits over $V{=}10$ values and asks whether two are equal
($G{=}S_{10}$); its $10^4$-world space admits exact marginals via a $2^{10}$ subset dynamic program, our
tractable ceiling (exact gradient used in Figure~\ref{fig:gradflow}). \textbf{connectivity} reads $2m$
MNIST digits as $m$ edges over $V$ vertices ($G{=}S_V$ vertex relabeling): each consecutive pair of
digits names an edge between two vertex identities, and the task asks whether the induced graph is
connected. We run it at $V\in\{6,8,10\}$, so $|G|{=}V!$ spans $720$ to over $3.6{\times}10^{6}$. The second property is the reward's
\emph{globalness}, how much of the graph its constraint binds at once. \textbf{reachability} asks whether
every pair of vertices lies within $L$ hops, coupling all edges jointly through a transitive closure.
\textbf{Hamiltonicity} asks whether a graph on $V{=}8$ vertices has a Hamiltonian cycle, an NP-complete
per-world reward where the program, not the network, is the expensive part.
\textbf{$3$-colorability} and \textbf{bipartiteness} are proper $3$- and $2$-colorings at the same $S_6$ as
connectivity at $V{=}6$, boundary controls that hold $|G|$ while varying the program. The graph tasks'
$V^{2m}$-world marginals have no known tractable form, and the tested SDD compilation times out at $V=5$ under our resource limits
(supplementary material),
 so we estimate the gradient by
sampling. A control, \textbf{$A$-terminal connectivity}, holds
$V{=}10$ but asks only whether $A$ labeled vertices are mutually connected, which shrinks the symmetry to
$S_A{\times}S_{V-A}$ and so separates the group size from the concept count.

\paragraph{Comparisons across symmetry sizes.} On connectivity we grow the vertex count $V$
from $6$ to $10$, so the relabeling group $S_V$ grows by four orders of magnitude
(Table~\ref{tab:vsweep}). \method{} escapes on $14$--$16$ of $16$ seeds at $K=16$ across these settings.
RLOO reaches comparable observed escape counts near $K=64$ at $V=6$ and $K=128$ at $V=8$.
At $V=10$, RLOO reaches $10$ of $16$ at $K=256$, versus \method{}'s $16$ at $K=16$
(unadjusted Fisher exact $p\approx .02$). IndeCateR reaches $14$ at $K=256$, an unresolved difference
($p\approx .48$). These comparisons vary graph size and concept count together with symmetry size. 
A control at fixed $V{=}10$, $A$-terminal connectivity, asks only whether $A$ labeled terminals are
mutually connected, which shrinks the reward's symmetry to $S_A{\times}S_{V-A}$ while the ten concept
classes stay fixed (Table~\ref{tab:connsub}). The queried property changes with $A$ (asking about $5$
terminals is easier than about all $10$), so the control isolates the symmetry from the concept count,
not from every aspect of task difficulty. IndeCateR moves monotonically with the symmetry, from chance
($0.50$) under $S_{10}$ to $0.95$ under $S_5{\times}S_5$; RLOO is not monotone across $A$ ($0.74$, $0.55$,
$0.87$, $0.53$), so we base the reading on IndeCateR and \method{}. At the smaller stabilizers IndeCateR's
per-concept enumeration overtakes \method{} ($0.95$ vs $0.84$ at $A{=}5$); \method{} remains above $0.7$ at every $A$ and has its largest lead at $A=10$. The same control tests a misspecified group: the full $S_V$ is invalid for $A<V$.
At $A=5$ and $A=7$ it is $252$ and $120$ times larger than the valid group. Accuracy is below the
correct-group result in both cases, below RLOO at $A=5$ and above RLOO at $A=7$.
At $A=9$, the invalid group is $10$ times larger and accuracy is similar ($0.87$ versus $0.88$).
The
$A{=}10$ column is the connectivity reward on this control's own data generator: RLOO, in its bimodal
transition regime, lands at $0.53$ here against $0.59$ in Table~\ref{tab:vsweep} ($1$ vs $3$ of $16$
escapes) while the saturated methods agree.

\begin{table}[t]\centering\small

{\setlength{\tabcolsep}{5pt}\begin{tabular}{lcccc}
\hline
$|G|$ & $14{,}400$ & $30{,}240$ & $362{,}880$ & $3.6{\cdot}10^6$ \\
 & ($A{=}5$) & ($A{=}7$) & ($A{=}9$) & ($A{=}10$) \\
\hline
RLOO & 0.74\sd{.16} & 0.55\sd{.08} & 0.87\sd{.01} & 0.53\sd{.10} \\
IndeCateR & 0.95\sd{.01} & 0.94\sd{.02} & 0.85\sd{.09} & 0.50\sd{.00} \\
\textbf{\method{}} & \textbf{0.84\sd{.12}} & \textbf{0.76\sd{.07}} & \textbf{0.88\sd{.01}} & \textbf{0.94\sd{.01}} \\
\method{} ($S_V$) & 0.68\sd{.09} & 0.64\sd{.12} & 0.87\sd{.01} & 0.94\sd{.01} \\
\hline
\end{tabular}}\normalsize
\caption{Symmetry-isolation control: $A$-terminal connectivity, fixed $V{=}10$ and $K{=}64$,
varying $|G|{=}A!(V{-}A)!$. Test accuracy: mean $\pm$ standard deviation over $16$ seeds.
The last row uses the full $S_V$, which does not preserve the reward when $A<10$.
Bold identifies \method{}.}
\label{tab:connsub}
\end{table}

On connectivity, Table~\ref{tab:cost} shows \method{} using a smaller sampling budget with higher
accuracy at the same reported time per training epoch and similar peak memory. At fixed $K$, the
table also shows extra time and memory for relabeling; a smaller sampling budget can offset this
overhead at the reported operating point. The training script times the training pass; the accuracy
values come from the separate $16$-seed evaluation.
\begin{table*}[t]\centering\small

{\begin{tabular}{lcccccc}
\hline
$V{=}6$ ($|G|{=}720$) & $K8$ & $K16$ & $K32$ & $K64$ & $K128$ & $K256$ \\
\hline
RLOO & 0.65\sd{.22}\esc{5} & 0.80\sd{.23}\esc{10} & 0.87\sd{.21}\esc{12} & 0.96\sd{.12}\esc{15} & 0.96\sd{.11}\esc{15} & 0.98\sd{.00}\esc{16} \\
IndeCateR & 0.51\sd{.01}\esc{0} & 0.54\sd{.11}\esc{1} & 0.81\sd{.23}\esc{10} & 0.89\sd{.18}\esc{13} & 0.95\sd{.12}\esc{15} & 0.98\sd{.00}\esc{16} \\
\textbf{\method{}} & \textbf{0.77\sd{.24}\esc{9}} & \textbf{0.93\sd{.16}\esc{14}} & \textbf{0.96\sd{.12}\esc{15}} & \textbf{0.99\sd{.00}\esc{16}} & -- & -- \\
\hline
$V{=}8$ ($|G|{=}40{,}320$) & $K8$ & $K16$ & $K32$ & $K64$ & $K128$ & $K256$ \\
\hline
RLOO & 0.53\sd{.11}\esc{1} & 0.56\sd{.15}\esc{2} & 0.65\sd{.21}\esc{5} & 0.87\sd{.18}\esc{13} & 0.96\sd{.00}\esc{16} & 0.96\sd{.00}\esc{16} \\
IndeCateR & 0.49\sd{.00}\esc{0} & 0.49\sd{.01}\esc{0} & 0.58\sd{.18}\esc{3} & 0.85\sd{.20}\esc{12} & 0.93\sd{.11}\esc{15} & 0.96\sd{.01}\esc{16} \\
\textbf{\method{}} & \textbf{0.84\sd{.21}\esc{12}} & \textbf{0.93\sd{.12}\esc{15}} & \textbf{0.94\sd{.12}\esc{15}} & \textbf{0.96\sd{.05}\esc{16}} & -- & -- \\
\hline
$V{=}10$ ($|G|{\approx}3.6{\times}10^6$) & $K8$ & $K16$ & $K32$ & $K64$ & $K128$ & $K256$ \\
\hline
RLOO & 0.50\sd{.00}\esc{0} & 0.51\sd{.01}\esc{0} & 0.53\sd{.10}\esc{1} & 0.59\sd{.17}\esc{3} & 0.64\sd{.20}\esc{5} & 0.78\sd{.21}\esc{10} \\
IndeCateR & 0.50\sd{.00}\esc{0} & 0.50\sd{.00}\esc{0} & 0.50\sd{.00}\esc{0} & 0.50\sd{.00}\esc{0} & 0.69\sd{.21}\esc{7} & 0.88\sd{.14}\esc{14} \\
\textbf{\method{}} & \textbf{0.91\sd{.11}\esc{15}} & \textbf{0.94\sd{.01}\esc{16}} & \textbf{0.94\sd{.01}\esc{16}} & \textbf{0.94\sd{.01}\esc{16}} & -- & -- \\
\hline
\end{tabular}}\normalsize
\caption{Symmetry-size scaling on connectivity: test accuracy (mean $\pm$ standard deviation, $16$ seeds)
by budget $K$ for $V\in\{6,8,10\}$ ($|G|{=}V!$). Superscript $\uparrow k$ marks the $k$ seeds that
escaped (test accuracy $>0.7$). Deviations are large because per-seed accuracy is bimodal, so the mean
tracks the escape fraction. \method{} uses tuned $M$ ($32$ at
$V{=}6$, $64$ at $V{\ge}8$); dashes mark budgets we did not run.}
\label{tab:vsweep}
\end{table*}

\begin{table}[t]\centering\small

{\begin{tabular}{lccc}
\hline
method ($V{=}10$) & s/epoch & peak MB & acc \\
\hline
RLOO $K{=}64$ & 1.8 & 832 & 0.59 \\
RLOO $K{=}256$ & 2.1 & 834 & 0.78 \\
IndeCateR $K{=}256$ & 88.2 & 936 & 0.88 \\
\textbf{\method{} $K{=}16,\,M{=}64$} & \textbf{2.1} & \textbf{832} & \textbf{0.94} \\
\method{} $K{=}64,\,M{=}64$ & 2.5 & 1088 & 0.94 \\
\hline
\end{tabular}}\normalsize
\caption{Connectivity $V{=}10$: training-pass epoch time and peak allocated GPU memory (one RTX 4090,
medians over $12$ epochs). The training script excludes validation/test evaluation and checkpoint
output from its timer; accuracy comes from the separate $16$-seed runs in Table~\ref{tab:vsweep}.}
\label{tab:cost}
\end{table}

\paragraph{A budget multiplier on globally-coupled rewards.} At reachability $L=4$, no baseline
escapes on more than $2$ of $16$ seeds at any tested budget, while \method{} escapes on $15$ at $K=64$
(Table~\ref{tab:reach}). This task requires all pairs to be reachable within the hop bound, coupling the
edge assignments globally.
\begin{table*}[t]\centering\small

{\begin{tabular}{lcccccc}
\hline
$L{=}3$ & $K8$ & $K16$ & $K32$ & $K64$ & $K128$ & $K256$ \\
\hline
RLOO & 0.52\sd{.01}\esc{0} & 0.55\sd{.11}\esc{1} & 0.55\sd{.11}\esc{1} & 0.58\sd{.15}\esc{2} & 0.75\sd{.23}\esc{8} & 0.89\sd{.18}\esc{13} \\
IndeCateR & 0.50\sd{.00}\esc{0} & 0.50\sd{.00}\esc{0} & 0.50\sd{.00}\esc{0} & 0.53\sd{.12}\esc{1} & 0.60\sd{.18}\esc{3} & 0.87\sd{.21}\esc{12} \\
\textbf{\method{}} & \textbf{0.86\sd{.20}\esc{12}} & \textbf{0.95\sd{.11}\esc{15}} & \textbf{0.98\sd{.00}\esc{16}} & \textbf{0.98\sd{.00}\esc{16}} & -- & -- \\
\hline
$L{=}4$ & $K8$ & $K16$ & $K32$ & $K64$ & $K128$ & $K256$ \\
\hline
RLOO & 0.50\sd{.01}\esc{0} & 0.51\sd{.01}\esc{0} & 0.54\sd{.12}\esc{1} & 0.51\sd{.01}\esc{0} & 0.57\sd{.16}\esc{2} & 0.54\sd{.12}\esc{1} \\
IndeCateR & 0.51\sd{.01}\esc{0} & 0.50\sd{.01}\esc{0} & 0.51\sd{.01}\esc{0} & 0.51\sd{.01}\esc{0} & 0.50\sd{.01}\esc{0} & 0.54\sd{.12}\esc{1} \\
\textbf{\method{}} & \textbf{0.54\sd{.11}\esc{1}} & \textbf{0.66\sd{.22}\esc{5}} & \textbf{0.75\sd{.23}\esc{8}} & \textbf{0.95\sd{.11}\esc{15}} & -- & -- \\
\hline
\end{tabular}}\normalsize
\caption{All-pairs reachability within $L$ hops ($V{=}6$): test accuracy (mean $\pm$ standard deviation,
$16$ seeds) by budget $K$; superscript $\uparrow k$ counts escaped seeds. \method{} uses $M{=}64$; dashes mark untested budgets.}
\label{tab:reach}
\end{table*}

\paragraph{An expensive per-world program.} Proposition~4's saving matters when the program dominates, so
we add a task whose per-world reward is NP-complete: Hamiltonicity at $V{=}8$, decided by a Held-Karp
$O(2^V V^2)$ solver. \method{} escapes at small $K$, while RLOO improves with larger budgets and IndeCateR does not
escape at the tested budgets (Table~\ref{tab:ham}).

\method{} at $K{=}16$ uses $16$ solver calls per input per update and reaches $0.88$ accuracy
versus RLOO's $0.80$ at $K{=}256$. Their escape-count difference is unresolved
($14$ versus $11$ of $16$, unadjusted Fisher exact $p\approx .39$). At $K{=}64$, \method{} escapes on more seeds
($16$ versus $11$, $p\approx .04$), with $4\times$ fewer program evaluations.
Larger $M$ leaves these program-evaluation counts
unchanged and adds relabeling and score computations.
IndeCateR calls the solver $KnV$ times per input per update and remains near chance at all tested budgets.

\begin{table}[t]\centering\small

{\begin{tabular}{llccc}
\hline
 & $K$ & test acc & escaped & \shortstack{calls/input/\\update} \\
\hline
RLOO & $16$ & 0.59\sd{.16} & $3/16$ & $16$ \\
RLOO & $64$ & 0.72\sd{.22} & $8/16$ & $64$ \\
RLOO & $256$ & 0.80\sd{.20} & $11/16$ & $256$ \\
IndeCateR & $16$ & 0.51\sd{.00} & $0/16$ & $2{,}304$ \\
IndeCateR & $64$ & 0.51\sd{.00} & $0/16$ & $9{,}216$ \\
IndeCateR & $256$ & 0.51\sd{.00} & $0/16$ & $36{,}864$ \\
\textbf{\method{}} & $16$ & \textbf{0.88\sd{.14}} & \textbf{14/16} & $16$ \\
\textbf{\method{}} & $64$ & \textbf{0.93\sd{.01}} & \textbf{16/16} & $64$ \\
\hline
\end{tabular}}\normalsize
\caption{Hamiltonicity ($V{=}8$, $|G|{=}40{,}320$), decided by a Held-Karp $O(2^V V^2)$ solver.
Test accuracy (mean $\pm$ standard deviation, $16$ seeds), escaped seeds, and
solver calls per input per update ($K$ for RLOO and \method{}, $KnV$ for IndeCateR).}
\label{tab:ham}
\end{table}

\paragraph{Symbolic calls and runtime.} The cost guarantee concerns symbolic evaluations. Relabeling
adds score work, so total runtime depends on the solver and implementation. On the batched GPU
Held-Karp benchmark at $V{=}8$, \method{}-$K16$ and RLOO-$K256$ each take about $14.3$~ms for reward
evaluation over $BK$ worlds, with $B{=}128$ inputs. Under serial evaluation with the same mean solve
time, program time scales with the call count. Multiplying measured mean CPU solve time by $BK$
gives projected program-only times of $1.1$~s and $17.4$~s, respectively, a ratio equal to the
$16{\times}$ call-count ratio. The supplementary material reports these measurements and projections
separately.

\paragraph{Where the advantage switches off.} Within-orbit variance measures the noise that exact
averaging removes. Our controlled logit-score measurements show how this variation changes with
perception sharpness (supplementary material). Our current diagnostic is empirical: we test whether increasing $K$ improves baseline learning reliability.
In these measurements, $3$-colorability, bipartiteness and connectivity at $V{=}6$ have similar sampled
within-orbit dispersion. On
\textbf{$3$-colorability} and \textbf{bipartiteness} vanilla RLOO already reaches $0.85$ by
$K{=}16$ and $0.92$ by $K{=}32$ respectively, and improves at larger $K$; \method{} leads at $K=8$, but the baselines catch up at larger budgets
 (supplementary material). At the same $V{=}6$,
\textbf{reachability} keeps RLOO near chance through $K=64$ and \method{} wins. Another contrast is
 \textbf{has-a-repeat} (one
repeated value decides the label): its group $S_{10}$ matches connectivity at $V=10$, so group size alone would predict similar gains. Instead its perception is easy, the
score-function estimators reach ${\approx}0.97$ at $K\ge8$ under the reported tuning and training budgets,
 and \method{} has no
edge (supplementary material): this control shows that a large group alone does not ensure a learning
benefit. On $3$-colorability \method{}'s accuracy rises with $M$ up to $M{=}64$ and falls
at larger $M$, a non-monotonicity we observe but do not explain, so we report $M{=}64$. NeSyDM, whose core
estimator is RLOO wrapped in a diffusion process, remains near chance under the epoch-$100$ stopping rule on the connectivity $V$-sweep, where
the graph runs use unconditional entropy;
 on has-a-repeat, where the conditional
objective is tractable, it is bimodal at every $K$ and stays below the score-function estimators
(supplementary material).

\begin{table}[t]\centering\small

{\begin{tabular}{lcccc}
\hline
 & \shortstack{conn\\$V{=}6$} & \shortstack{conn\\$V{=}8$} & \shortstack{conn\\$V{=}10$} & \shortstack{has-a-\\repeat} \\
\hline
random-init & 0.27 & 0.21 & 0.16 & 0.16 \\
\hline
RLOO       & 0.77 & 0.46 & 0.33 & 0.97 \\
IndeCateR  & 0.46 & 0.35 & 0.27 & 0.97 \\
NeSyDM     & 0.36 & 0.33 & 0.26 & 0.51 \\
\textbf{\method{}} & \textbf{0.92} & \textbf{0.94} & \textbf{0.98} & 0.98 \\
\hline
RLOO $K{=}256$ & 0.99 & 0.99 & 0.72 & -- \\
\hline
\end{tabular}}\normalsize
\caption{Concept accuracy up to relabeling: accuracy under the best global value-permutation, fit held-out
by two-fold cross-fit over the test instances ($16$ seeds; $K=16$ except the last row). The random-init
row scores an untrained CNN the same way. RLOO at $K=256$ has large between-seed variation at $V=10$
($0.72\pm.34$). This metric measures agreement after relabeling, not recovery of the original concept names.}
\label{tab:concept}
\end{table}

\paragraph{Input and graph shifts.} Frozen ten-vertex \method{} models ($K=16$, $16$ seeds) lose $1.39$ percentage points under the
larger tested Gaussian blur and up to $4.33$ under edge-count changes. These checks cover only the
specified shifts; the supplementary material gives the protocols and baseline comparisons.

\paragraph{Negative controls.} A large group does not ensure a learning advantage (per-task results
in the supplementary material). On synthetic has-a-repeat with easy per-value embeddings, every
estimator escapes on $8$ of $8$ seeds even at $V{=}100$. On Kandinsky~\citep{rsbench}, RLOO and
\method{} reach perfect selected-epoch accuracy on all tested seeds. These outcomes do not measure
whether orbit averaging removes variance. On visual Sudoku, all tested sampling estimators remain at
majority-class accuracy ($0.513$). Its sparse satisfying assignments illustrate a limitation: averaging
relabelings cannot create positive rewards when the sampled worlds all fail. In the reachability family,
all estimators perform worse at $L{=}4$ than at $L{=}3$, despite the higher sampled satisfying fraction
($35\%$ versus $19\%$). A less informative reward is a possible explanation, which these accuracy
comparisons do not isolate from other causes.
\section{Related work}
\label{sec:related}
\paragraph{Sampling-based neuro-symbolic learning.} Exact probabilistic NeSy methods such as DeepProbLog compile the program and differentiate weighted
model counting \citep{deepproblog}, which is \#P-complete in general \citep{valiant1979}. Our bounded
compilation test reports the limits of the tested SDD approach (supplementary material). Other methods
include semantic loss \citep{xu_semanticloss}, DeepStochLog \citep{winters_deepstochlog}, and Scallop
\citep{huang_scallop}; we did not benchmark their scalability on these graph tasks.
Approximate approaches include sampling and learned inference: A-NeSI trains a neural surrogate
for the inference \citep{anesi}, NeSyDM casts it as masked discrete diffusion \citep{nesydm}, and the
score-function estimators RLOO \citep{kool_rloo} and IndeCateR \citep{indecater} lower variance with a
leave-one-out baseline and per-concept enumeration, respectively. \method{} joins this family but exploits the \emph{symmetry of the
reward}; IndeCateR's per-concept conditioning is another variance-reduction approach and performs better on the
$A$-terminal tasks at $A=5,7$ (Table~\ref{tab:connsub}). In three-seed follow-ups, neither orbit-conditioned
IndeCateR nor an equal average of the two losses exceeded the mean accuracy of the stronger standalone
method at the tested settings (supplementary material).
 Other learners regularize the entropy of the constrained concept distribution \citep{ahmed_entropyreg}.

\paragraph{Symmetry-aware inference.} The reward symmetry could instead be exploited inside the
\emph{inference}: lifted and first-order model counting collapse a weighted count over exchangeable domains
into orbit counts \citep{lifted_wmc}, and exchangeability makes classes of probabilistic inference
tractable \citep{sym_modelcount}. Reward-preserving relabelings need not preserve the model probabilities,
so reward symmetry alone does not establish the exchangeability these methods exploit. Such methods would complement \method{}, which acts on
the estimator, not the inference.

\paragraph{Reasoning shortcuts.} Reward symmetry can permit reasoning shortcuts because task labels cannot distinguish assignments
within an orbit \citep{marconato_rs, rsbench}. Prior work formalizes this as a constraint
automorphism group but repairs a fixed task by adding pinning constraints \citep{rs_constraints};
learning-time methods act on the model, flagging shortcut-prone concepts with ensembles \citep{bears} or
letting the posterior represent concept dependencies \citep{vankrieken_independence, nesydm}. Ambiguity-Aware Abductive Learning \citep{pmlr-v235-he24j} weights multiple valid concept assignments
by model probabilities. \method{} exploits reward-preserving symmetries to average assignment scores
while reusing symbolic evaluations. A Learnability Analysis on Neuro-Symbolic Learning
\citep{He_2025} studies when task supervision identifies concepts; \method{} studies efficient gradient
estimation despite ambiguity between equivalent assignments.

\paragraph{Orbit-averaging and symmetry in gradient estimation.} \method{} exploits relabelings of
latent concept assignments that leave the symbolic query's answer unchanged. We evaluate the query
once and reuse its result across these relabelings, averaging their scores with model-probability
weights (Proposition~4). \citet{orbit_diffusion} instead average denoising targets under data symmetries.
Both methods use Rao--Blackwellization and self-normalized importance sampling with the identity
included; Tong et al. reuse neural evaluations, while \method{} reuses symbolic evaluations.
\citet{chendobriban} analyze averaging under data-distribution invariance. \method{} requires
query-answer invariance, even when equivalent assignments have different model probabilities.
Propositions~1--3 apply the classical conditional-expectation argument to this reward-gradient
construction, establishing mean preservation, variance reduction and reduced mean-squared error.
\citet{liu19c} partition discrete outcomes by probability mass; we use reward orbits. Other approaches
exploit policy symmetries \citep{pg_symmetries}, average network predictions \citep{puny_fa}, or
canonicalize inputs \citep{kaba_canon}.

\section{Discussion and limitations}
\label{sec:discussion}
We note five limitations.
\begin{itemize}
  \item \textbf{Orbit-averaging with dependency modeling.} The tested NeSyDM score modification
  produced no escaping run in the reported connectivity search. 
 This outcome
  concerns a particular implementation and search. How best to combine orbit-averaging with dependency
  modeling remains future work.
  \item \textbf{Applicability and future work.} Reward symmetries can arise in natural tasks whose
  outputs depend on relationships among latent concepts. For example, visual question answering includes
  queries about whether objects have the same or different colors or shapes~\citep{Hudson_2019}.
  These can admit large groups of consistent latent-label permutations when the complete query preserves
  those relabelings.
  RSBench's MNLogic admits at most the Boolean $0{\leftrightarrow}1$ swap, while MNMath's equations
  admit no nontrivial digit relabeling. These small groups ($|G|\le2$) offer few alternative assignments
  to average over.

  We focus on the theoretical properties of orbit-averaged gradients and controlled experiments that
  test when they help. Broader application studies and automatic discovery of suitable groups remain
  future work.
  \item \textbf{Optimization beyond the equality model.} Guarantees at practical update budgets and
  for finite-$M$ benchmark training remain open.

  \item \textbf{Finite-$M$ approximation error.} On the small enumerable groups
 the measured fixed-world bias decays
  with $M$, grows with the group, and peaks when perception is uncertain (relative bias up to $0.79$ at
  near-flat belief; supplementary material). Our bias measurements stop at $|G|{=}720$. At $|G|{\approx}3.6{\times}10^6$ with
  $M{=}64$, the estimator uses only a small sample of relabelings; we did not measure its distance
  to the exact orbit average.

  \item \textbf{Tuning and sampling budgets.} On graph tasks, RLOO and IndeCateR search $3$ learning rates
  and \method{} searches $9$ configurations (rates ${\times}\,M$), selected at $K{=}16$.
  Per-$K$ tuning or larger $K$ may narrow the connectivity gap: at $V{=}10$, RLOO's escape counts rise
  ($0,0,1,3,5,10$ of $16$ across $K{=}8$ to $256$) at nearly flat wall-clock, although program evaluations
  grow linearly with $K$.

\end{itemize}

\section{Conclusion}
\method{} averages scores over reward-preserving relabelings without additional program evaluations.
Exact averaging removes within-orbit variance; the sampled estimator improves learning on the tested
connectivity and reachability tasks. On Hamiltonicity it reaches $0.88$ accuracy versus RLOO's $0.80$
with $16\times$ fewer solver calls.
 Broader applications and combinations with dependency modeling
remain future work. 
\section*{AI use statement}
We used AI assistants for manuscript editing, code development, experimental analysis,
exploratory mathematical reasoning, and Lean formalization. The authors take responsibility
for the paper's content.

\section*{Funding}
This work was supported by funding from King Abdullah University of Science and Technology (KAUST) Office of Sponsored Research (OSR) under Award Nos.\ URF/1/5041-01-01, REI/1/5235-01-01, REI/1/4938-01-01 and REI/1/5659-01-01. We acknowledge the KAUST Supercomputing Laboratory and the Ibex cluster for computational resources.

\bibliography{references}

\clearpage
\appendix
\section*{Technical appendix}
\setcounter{table}{0}
\renewcommand{\thetable}{A\arabic{table}}
\setcounter{figure}{0}
\renewcommand{\thefigure}{A\arabic{figure}}
\setcounter{equation}{0}
\renewcommand{\theequation}{A\arabic{equation}}
\setcounter{algorithm}{0}

\noindent This appendix gives training and evaluation protocols, proofs of Propositions~1--4,
estimator measurements, combination and distribution-shift studies, the RLOO training update, the equality-model training theorem and the
finite-$M$ orbit-score bound. Proposition numbers refer to the main paper; tables and figures are
numbered within this appendix.
\section{Hyperparameters}
\label{app:hp}
Tuning budgets vary by task and method. We report the selected configurations over $16$ seeds, with the control-task exceptions specified in the protocol.

\paragraph{Shared.} Perception is a small CNN: two $3{\times}3$ convolutions ($16$ then $32$ channels), each
followed by max-pooling, a $64$-unit hidden layer, and a linear head to $V$ classes
($\approx 1.1{\times}10^5$ parameters). We train with Adam and batch size $128$ for up to $1000$ epochs with
early stopping at patience $120$ on validation, select the best-validation epoch, and evaluate on the test
split over $16$ seeds. Patience counts $120$ consecutive validation checks without an improvement in validation accuracy
greater than $10^{-4}$.
We decode test accuracy per family: on has-a-repeat we threshold the model's exact label
marginal under the concept belief (the weighted model count) at $1/2$; on the graph tasks we apply the
program to the argmax concepts. The objective is the negative-log-likelihood control-variate form, and every run
saves per-instance predictions and the best-validation checkpoint.

\paragraph{Protocol.} At $K{=}16$, the connectivity ($V{=}6$) and $3$-colorability baseline searches use
three seeds per configuration; \method{} uses one. The connectivity searches at $V\in\{8,10\}$ use one
seed per configuration for all three methods. On has-a-repeat, \method{} searches at $K{=}16$ with
one seed; the baseline reruns evaluate each learning rate over $16$ seeds at each
$K\in\{4,8,16,64\}$.
RLOO and IndeCateR search the learning rate over
$\{10^{-3},3{\times}10^{-4},10^{-4}\}$, and \method{} searches lr $\times M$ over the same rates and
$M\in\{16,32,64\}$. \method{} at $M{=}1$ (the identity relabeling only) is exactly RLOO, and IndeCateR sums each concept
exactly over its $V$ values.
The sample budget is $K\in\{8,16,32,64\}$, extended to $\{128,256\}$ wherever a baseline had not
converged (and for \method{} on $3$-colorability), and down to $K{=}4$ on has-a-repeat. Seeds are the
integers $0$ to $15$ ($0$ to $7$ for the synthetic control, $0$ to $1$ for Kandinsky, $0$ to $2$ for
Visual Sudoku).
Table~\ref{tab:hp} lists the selected configurations.

\paragraph{Compute environment.} The original learning experiments ran on
NVIDIA A100 and V100 GPUs, with $24$~GB of host memory requested per job. We instead took the cost and timing measurements (the main paper's cost table and Table~\ref{tab:hamtime}) on a single NVIDIA RTX 4090, so the
reported wall-clock numbers come from one fixed device and are directly comparable across methods. For the original studies, the
software stack is Python~3.10, PyTorch~2.5 with CUDA, torchvision~0.20, NumPy~1.26, and SciPy~1.11 on Linux;
exact versions are pinned in \texttt{requirements.txt} in the code supplement.

\section{Proofs of Propositions 1--4}
\label{app:proofs}
We give the proofs over $\mathbb{R}$. Fix $x$, $y$ and $\theta$, set $q(w)=p_\theta(w\mid x)>0$,
$s(w)=\nabla_\theta\log p_\theta(w\mid x)$ and $r(w)=\mathbf{1}[\varphi(w)=y]$, and let a finite group $G$
act on the finite world space $\mathcal{W}$ with $G$-invariant $r$ (constant on every orbit).
All norms are Euclidean. We sample a
world $w\sim q$; the vanilla estimator is $V(w)=r(w)\,s(w)$ and the orbit-averaged estimator is
$O(w)=r(w)\,\bar{s}(w)$ with $\bar{s}(w)=\mathbf{E}[s\mid \mathrm{Orb}(w)]$, the $q$-weighted average of
$s$ over the orbit of $w$. Throughout, the conditioning is on the orbit partition of $\mathcal{W}$ under
$q$. The mean identities hold coordinatewise. Sums of elementwise variances and squared errors give
the vector results; $\mathrm{Var}$ denotes the sum of the elementwise variances.

\paragraph{Formal verification.}
In Lean~4 with Mathlib (code supplement \texttt{lean/}), \texttt{OrbitRB.lean} verifies scalar moment
identities and inequalities for $\mathbb{Q}$-valued functions $q$, $s$ and $r$ on a finite world set with
a finite group action, positive $q$ and $G$-invariant $r$. \texttt{OrbitCost.lean} verifies
Proposition~4's reward-evaluation count and the soundness of reward reuse. The moment certificates
treat supplied scalar scores in $\mathbb{Q}$. The written proofs use the normalized model law
$q(w)=p_\theta(w\mid x)$ and apply the scalar argument over $\mathbb{R}$ to each coordinate of the model score.
 The
theorems are \texttt{unbiased} (Proposition~1, same mean as vanilla); \texttt{second\_moment\_le} with the
closed form \texttt{var\_gap\_eq} (Proposition~2, the second moment drops by exactly the $r^2$-weighted
within-orbit variance of the score, $\sum_x q\,s^2 - S_{\mathrm{sum}}^2/W$); \texttt{mse\_le} (Proposition~3,
the mean-squared error to the exact gradient is no larger); and \texttt{rewardEvalCost\_indep\_M} with
\texttt{rewardEvalCost\_le\_K} (Proposition~4, the reward-evaluation cost equals the number of distinct orbit
classes among the $K$ sampled worlds, hence $\le K$ and independent of $M$), resting on the soundness lemma
\texttt{reward\_const\_on\_class}. The Lean statement describes a memoized evaluator keyed on the orbit
class; the released \texttt{rloo\_loss} does not memoize and evaluates the program on exactly the $K$
sampled worlds, never on a relabeling, so the Lean statement bounds the count by the number of distinct
classes while the implementation realizes plain $K$, both independent of $M$. The proofs are \texttt{sorry}-free; \texttt{\#print axioms} on each theorem
in the code supplement reports its axiom profile.
The finite-$M$ bound in Section~\ref{app:finiteM} has a separate single-orbit certificate for supplied
vectors over $\mathbb{R}$ in \texttt{OrbitConcentration.lean}.
The equality-model training theorem in Section~\ref{app:trainingadvantage} has a separate certificate over $\mathbb{R}$ in \texttt{OrbitEscapeTraining.lean}. These certificates concern ideal mathematical
constructions; the Python implementation, Adam and floating-point execution are outside their scope.

\paragraph{Proposition 1 (unbiased).} Because $r$ is constant on each orbit,
$O(w)=r(w)\,\mathbf{E}[s\mid\mathrm{Orb}(w)]=\mathbf{E}[rs\mid\mathrm{Orb}(w)]=\mathbf{E}[V\mid\mathrm{Orb}(w)]$.
The tower property of conditional expectation gives
$\mathbf{E}[O]=\mathbf{E}\big[\mathbf{E}[V\mid\mathrm{Orb}]\big]=\mathbf{E}[V]=g^\star$. \hfill\rule{0.45em}{0.45em}

\paragraph{Proposition 2 (variance reduction).} With $O=\mathbf{E}[V\mid\mathrm{Orb}]$, the law of total
variance gives
$\mathrm{Var}[V]=\mathbf{E}\big[\mathrm{Var}[V\mid\mathrm{Orb}]\big]+\mathrm{Var}\big[\mathbf{E}[V\mid\mathrm{Orb}]\big]
=\mathbf{E}\big[\mathrm{Var}[V\mid\mathrm{Orb}]\big]+\mathrm{Var}[O]$. Hence
$\mathrm{Var}[V]-\mathrm{Var}[O]=\mathbf{E}\big[\mathrm{Var}[V\mid\mathrm{Orb}]\big]\ge 0$, the average
within-orbit variance of $rs$. On an orbit, $r$ is a constant, so
$\mathrm{Var}[V\mid\mathrm{Orb}]=r^2\,\mathrm{Var}[s\mid\mathrm{Orb}]$: the gap is the $r^2$-weighted
within-orbit variance of the score (the Lean closed form \texttt{var\_gap\_eq}), and it vanishes on orbits
the reward rejects ($r{=}0$). \hfill\rule{0.45em}{0.45em}

\paragraph{Proposition 3 (closer to the exact gradient).} Both estimators are unbiased for $g^\star$
(Proposition~1), so mean-squared error to $g^\star$ equals variance:
$\mathbf{E}\|O-g^\star\|^2=\mathrm{Var}[O]$ and $\mathbf{E}\|V-g^\star\|^2=\mathrm{Var}[V]$. Proposition~2
gives the difference, exactly the average within-orbit variance of $rs$. \hfill\rule{0.45em}{0.45em}

\paragraph{Proposition 4 (reward-evaluation cost).} A relabeling never leaves the orbit:
$g\cdot w\in\mathrm{Orb}(w)$ for every $g\in G$. Because $r$ is constant on orbits, all $M$ relabelings of
a sampled world share that world's reward value, so a memoized evaluator keyed on the orbit class calls
the program $\varphi$ once per distinct class among the $K$ sampled worlds. The count is therefore at most
$K$ and does not depend on $M$; a naive re-evaluation on every relabeled world would use $MK$ calls. The
released implementation does not memoize: it evaluates $\varphi$ on the $K$ sampled worlds as drawn and
never on a relabeling, so it realizes exactly $K$ calls. The Lean statement bounds the count by the
number of distinct classes; the implementation realizes plain $K$; both are independent of $M$.
\hfill\rule{0.45em}{0.45em}

\section{Additional experimental details}
\label{app:experimental-details}
\begin{table*}[t]\centering\small

{\begin{tabular}{lccccc}
\hline
task & $V$ & $m$ & RLOO lr & IndeC. lr & \method{} (lr, $M$) \\
\hline
has-a-repeat     & 10 & --  & 3 & 3 & (10, 32) \\
connectivity     & 6  & 7   & 3 & 1 & (10, 32) \\
connectivity     & 8  & 9   & 1 & 1 & (10, 64) \\
connectivity     & 10 & 12  & 1 & 1 & (3, 64) \\
$3$-colorability & 6  & 7   & 1 & 1 & (10, 64) \\
bipartiteness    & 6  & 7   & 3 & 1 & (10, 32) \\
reach $L{=}3$    & 6  & 7   & 1 & 3 & (3, 64) \\
reach $L{=}4$    & 6  & 7   & 3 & 1 & (1, 64) \\
$A$-terminal     & 10 & 12  & 1 & 1 & (3, 64) \\
Hamiltonicity    & 8  & 9   & 10 & 1 & (3, 64) \\
\hline
synthetic control & 20--100 & -- & 10 & 10 & (10, 16) \\
Kandinsky        & --  & --  & 10 & -- & (10, 16) \\
Visual Sudoku    & 4   & --  & 10 & 10 & (10, 16) \\
\hline
\end{tabular}}\normalsize
\caption{Selected configurations (selected by the task-specific searches described above). Learning rates are in units of $10^{-4}$;
$M$ is \method{}'s orbit-sample count. The bottom block gives the negative controls, which use the shared
default configuration (lr $10^{-3}$, $M{=}16$) with no per-method search; we did not run IndeCateR on
Kandinsky.}
\label{tab:hp}
\end{table*}

\paragraph{Tasks.} has-a-repeat reads $n{=}4$ MNIST digits over $V{=}10$ values ($G{=}S_{10}$), with a
$50$k/$10$k train/validation split of MNIST train and the MNIST test set. The graph tasks read $2m$ images
as $m$ edges over $V$ vertices ($G{=}S_V$): connectivity at $V\in\{6,8,10\}$, $3$-colorability and
bipartiteness at $V{=}6$, reachability$\le\!L$ at $V{=}6$ with $L\in\{3,4\}$, and the $A$-terminal control
at $V{=}10$ with $A\in\{5,7,9,10\}$ (symmetry $S_A{\times}S_{V-A}$). All use balanced labels and $8$k
training graphs with $4$k each for validation and test.

\paragraph{Task rewards.} Each world is $2m$ digit values read as $m$ undirected edges on $V$ vertices, and
the reward is a property of that graph, invariant under relabeling the vertices. \emph{Connectivity} asks
whether the graph is connected (its transitive closure reaches all $V$ nodes); \emph{reachability}$\le\!L$,
whether every pair of nodes is within $L$ hops (all-pairs, so the full $S_V$ symmetry is preserved);
\emph{$3$-colorability}, whether a proper $3$-coloring exists (NP-complete, checked exactly by enumerating
the $3^V$ colorings); \emph{bipartiteness}, whether the graph is $2$-colorable, equivalently has no odd
cycle; \emph{Hamiltonicity}, whether a Hamiltonian cycle exists (Held-Karp $O(2^V V^2)$); and
\emph{$A$-terminal connectivity}, whether the terminals $\{0,\dots,A{-}1\}$ are mutually connected (invariant
under $S_A{\times}S_{V-A}$ rather than the full $S_V$). Colorability and bipartiteness are global properties:
a $4$-clique is one obstruction to $3$-colorability, while any odd cycle prevents bipartiteness.

\paragraph{Graph generation.} Labels are balanced $50/50$. For connectivity, colorability, bipartiteness and
Hamiltonicity we construct each class directly: a positive from a random spanning tree, proper $k$-partition,
or Hamiltonian cycle plus filler edges, and a negative by embedding an obstruction (an isolated component, a
$K_4$, or a triangle) or, for Hamiltonicity, by resampling random edges until no cycle exists. For
reachability we draw hub graphs (a star has diameter $2$) and random graphs, label each by the true reward,
and rejection-sample into balanced buckets. We then render each vertex value with a uniformly drawn MNIST
image of that digit. This balancing is a property of the dataset only; the ``satisfying fraction'' quoted for
reachability ($19\%$ and $35\%$ at $L{=}3,4$) is instead the fraction of \emph{sampled} worlds that meet
the reward under a near-uniform belief, which sets how often the sampled gradient sees signal.

\begin{figure}[h]\centering
\includegraphics[width=0.82\columnwidth]{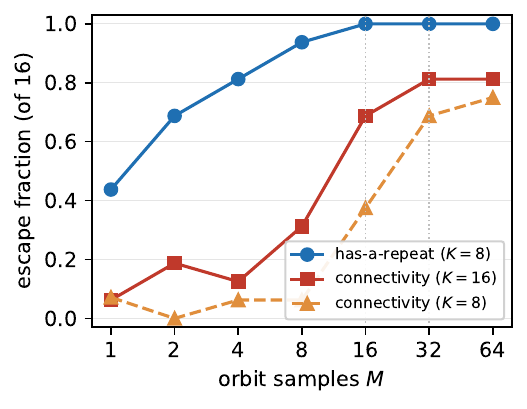}

\caption{$M$-sweep: escape fraction (of $16$ seeds with test accuracy above $0.7$) against the number of orbit samples
$M$. This is a post-hoc sensitivity analysis, not the selection criterion: we selected $M$ in the
$K=16$ single-seed search (Table~\ref{tab:hp}). The escape fraction rises then saturates, so above the
per-task plateau the results are insensitive to the choice of $M$. Larger $M$ adds relabeling and
score computation but no program evaluations (Proposition~4 in the main paper);
 on $3$-colorability the mean accuracy declines
again beyond $M{=}64$ (main paper).}
\label{fig:msweep}
\end{figure}

\begin{figure}[h]\centering
\includegraphics[width=\columnwidth]{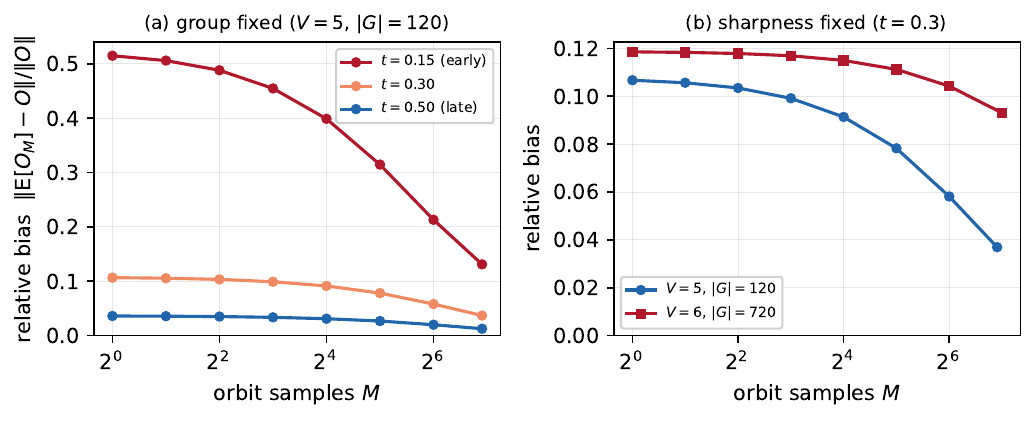}
\caption{Finite-$M$ conditional bias for fixed original worlds, averaged in norm, against the exact orbit
average over the whole group, enumerable at $V{=}5$ ($|G|{=}120$) and $V{=}6$ ($|G|{=}720$) connectivity (controlled
perception, $256$ worlds, $1500$ relabeling draws). (a) At a fixed group the relative bias shrinks with $M$
in every regime and is largest when perception is uncertain. (b) At a fixed sharpness a larger group needs a
larger $M$ for the same bias. The estimate is consistent: the bias vanishes as $M\to\infty$.}
\label{fig:biasM}
\end{figure}

\begin{figure}[h]\centering
\includegraphics[width=\columnwidth]{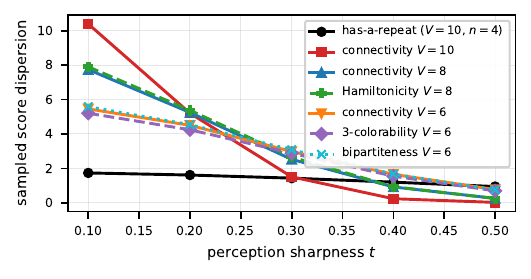}
\caption{Estimated reward-weighted within-orbit score dispersion versus perception sharpness $t$
($t{=}0$ uniform, $t{=}1$ certain). Scores are derivatives of the log model probability with respect to
concept logits. For each of $256$ controlled instances, we draw $K{=}32$ worlds and use a shared pool of
$M{=}32$ relabelings, including the identity, to compute the self-normalized weighted dispersion. This
estimates the within-orbit term in Proposition~2. Dispersion decreases as perception sharpens in the
plotted settings; graph tasks at the same $V$ have similar curves.}
\label{fig:varratio}
\end{figure}

\paragraph{Estimator measurements.} Three figures examine training outcomes and score estimates.
Figure~\ref{fig:msweep} sweeps the orbit-sample count $M$ and shows the escape fraction saturating above a
per-task plateau. Figure~\ref{fig:biasM} measures the finite-$M$ conditional bias of the self-normalized
average for fixed original worlds against the exact orbit average, enumerable at $V\in\{5,6\}$.
These measurements average bias norms over fixed worlds; the bound in Section~\ref{app:finiteM} also
averages over a model-drawn anchor. Figure~\ref{fig:varratio} estimates
reward-weighted within-orbit score dispersion in logit coordinates under controlled
perception.

\paragraph{Escape-count comparisons.} Table~\ref{tab:fisher} reports two-sided Fisher exact tests
on the printed escape counts from $16$ seeds. The $14$ reported $p$-values are unadjusted for multiple
comparisons and should be interpreted as individual comparisons. In particular, the ten-vertex
comparison against IndeCateR at $K=256$ and the Hamiltonicity comparison against RLOO at $K=256$
with \method{} at $K=16$ remain unresolved. This does not establish equivalence.

\begin{table*}[t]\centering\small

{\small\begin{tabular}{lccccc}
\hline
task & our $K$ & baseline & ours & base. & $p$ \\
\hline
conn $V{=}6$ & $16$ & RLOO-$K16$ & $14$ & $10$ & $.22$ \\
conn $V{=}6$ & $16$ & IndeC-$K16$ & $14$ & $1$ & $7{\times}10^{-6}$ \\
conn $V{=}8$ & $16$ & RLOO-$K16$ & $15$ & $2$ & $7{\times}10^{-6}$ \\
conn $V{=}8$ & $16$ & IndeC-$K16$ & $15$ & $0$ & $6{\times}10^{-8}$ \\
conn $V{=}10$ & $16$ & RLOO-$K16$ & $16$ & $0$ & $3{\times}10^{-9}$ \\
conn $V{=}10$ & $16$ & RLOO-$K256$ & $16$ & $10$ & $.018$ \\
conn $V{=}10$ & $16$ & IndeC-$K256$ & $16$ & $14$ & $.48$ \\
reach $L{=}3$ & $16$ & RLOO-$K16$ & $15$ & $1$ & $9{\times}10^{-7}$ \\
reach $L{=}3$ & $16$ & IndeC-$K256$ & $15$ & $12$ & $.33$ \\
reach $L{=}4$ & $64$ & RLOO-$K128$ & $15$ & $2$ & $7{\times}10^{-6}$ \\
reach $L{=}4$ & $64$ & IndeC-$K256$ & $15$ & $1$ & $9{\times}10^{-7}$ \\
Ham.\ $V{=}8$ & $16$ & RLOO-$K256$ & $14$ & $11$ & $.39$ \\
Ham.\ $V{=}8$ & $64$ & RLOO-$K256$ & $16$ & $11$ & $.043$ \\
Ham.\ $V{=}8$ & $64$ & IndeC-$K256$ & $16$ & $0$ & $3{\times}10^{-9}$ \\
\hline
\end{tabular}}\normalsize
\caption{Two-sided Fisher exact tests on escape counts (of $16$ seeds), computed from the counts printed
in the main paper's tables. \method{} at its operating budget against each baseline, matched on $K$ and
at the baseline's largest budget or, for reachability $L=4$ RLOO, its highest escape count.}
\label{tab:fisher}
\end{table*}

\paragraph{Effective sample size.} The effective sample size measures how many sampled relabelings
contribute to the weighted score average. For normalized weights $\tilde{w}_m$, it equals
$1/\sum_m\tilde{w}_m^2$. It equals $M$ for equal weights and approaches $1$ when one sampled relabeling
dominates. Table~\ref{tab:ess} shows distributed weights at initialization and concentrated weights at the
selected checkpoint. In the controlled experiments, ESS and measured conditional bias decrease together
as the belief sharpens. ESS does not identify the dominant relabeling or establish equality with RLOO
or the exact orbit average.

\begin{table*}[t]\centering\small

{\begin{tabular}{lcc}
\hline
controlled $V{=}6$, sharpness $t$ & ESS\,$/64$ & rel.\ bias \\
\hline
$0.05$ (near-flat) & $14.0$ & $0.79$ \\
$0.10$ & $2.4$ & $0.67$ \\
$0.20$ & $1.3$ & $0.23$ \\
$0.30$ & $1.2$ & $0.10$ \\
$0.50$ & $1.1$ & $0.04$ \\
\hline
real $V{=}10$ perceptor & ESS\,$/64$ & \shortstack{mean max.\\concept prob.} \\
\hline
init (fresh CNN) & $51.2$ & $0.118$ \\
converged (best-val) & $1.0$ & $0.995$ \\

\hline
\end{tabular}}
\normalsize
\caption{Effective sample size (ESS) at $M{=}64$. Top: controlled perception at $V{=}6$ ($|G|{=}720$), with
conditional relative bias against the exact orbit score. Bottom: the initialized and best-validation
$V{=}10$ perceptors. The last column reports the mean maximum concept
probability.}
\label{tab:ess}
\end{table*}

\paragraph{NeSyDM implementation check.} We run the unmodified NeSyDM MNIST-Add ($N{=}4$) task
from its repository in our environment with the published configuration. It reaches
$91.4\%\,({\pm}0.5)$ sum accuracy, compared with the published $92.49\%\,({\pm}0.98)$, with
$98.9\%$ per-digit accuracy. This checks the upstream code in our environment; the graph experiments
use a task-specific adapter.
\paragraph{NeSyDM.} NeSyDM uses the same CNN and reward. On the graph tasks it uses unconditional entropy,
because the conditional variant needs a tractable constraint circuit that we did not obtain for these
programs; this matches
NeSyDM's own scalability benchmarks, which also use unconditional entropy. On has-a-repeat, whose $10^4$-world
space makes the constraint circuit tractable, we instead use the exact conditional entropy, the more faithful
objective, and give it the same budget as every other method: $1000$ epochs, patience $120$, and no
epoch-$100$ stop. The connectivity tuning grid specifies learning rates
$\{10^{-4},3\times10^{-4},10^{-3}\}$ and entropy weights $\gamma_H\in\{0.1,0.5,1.0,1.6,2.5\}$
at $K=16$, seed $0$: $15$ configurations per $V\in\{6,8,10\}$, or $45$ in total.
Diffusion settings retain the released defaults ($8$ denoising steps, first-hitting sampling,
$w$-denoising weight $2\times10^{-5}$). The recorded connectivity protocol applies an additional
stop in tuning and in the reported $16$-seed runs: at epoch index $100$ (counting from $0$), stop if
the stored best validation accuracy is below $0.55$. This limits the comparison to the tested horizon;
later recovery remains possible.
Under this stopping rule, the connectivity grid remains near chance
 (best lr
$10^{-4}$, $\gamma_H{=}0.1$), and the reported $16$-seed runs at that configuration give task accuracy
$0.500{\pm}0.006$ at $V{=}6$, $0.493{\pm}0.006$ at $V{=}8$, and $0.501{\pm}0.001$ at $V{=}10$, with no
seed above $0.52$ ($0$ of $16$ escape at every $V$); on has-a-repeat NeSyDM is bimodal
(Table~\ref{tab:hasrep}). We also tested an orbit-averaged NeSyDM score on connectivity. The recorded search used
$3$ learning rates, $5$ entropy weights and $3$ values of $M$ ($45$ configurations) and reported no
escaping run.
The selected has-a-repeat configuration is lr $3{\times}10^{-4}$, entropy weight $\gamma_H{=}0.01$,
$w$-denoising weight $10^{-4}$, exact conditional entropy, and $K{=}16$, chosen on a separate has-a-repeat
grid that also swept smaller entropy weights down to $\gamma_H{=}0.01$ and the $w$-denoising weight.

\paragraph{Symmetry-isolation control.} The $A$-terminal connectivity table appears in the main paper: it
holds $V{=}10$ and asks only whether the $A$ labeled terminals $\{0,\dots,A{-}1\}$ are mutually connected,
so the symmetry shrinks to $S_A{\times}S_{V-A}$ while the concept count stays fixed, and its final row
averages over the misspecified full $S_V$ overgroup. Its data generator draws the same two proposal
families as connectivity (spanning-tree-plus-filler and split graphs), then labels each candidate by the
true $A$-terminal reward and rejection-samples into balanced buckets. The $A{=}10$ column is therefore the
connectivity reward on a different dataset draw. At $A{=}10$ the restricted-group row and the full-$S_V$
row are moreover the same code path, since the implementation restricts the sampled relabelings only when
$0<A<V$: their agreement there is by construction, not an empirical result (and at $A{=}10$ the full
$S_V$ is the correct group, so neither row is misspecified).

\paragraph{Program-evaluation time on Hamiltonicity.} Table~\ref{tab:hamtime} separates measured
reward-evaluation time from projected serial cost. We generate uniformly random graph assignments
with $V{+}1$ edge slots and independent uniformly drawn endpoints. The CPU benchmark runs a
Python/NumPy Held-Karp solver one graph at a time and reports the mean time ($400$ worlds at $V{=}8$
and $V{=}12$; $30$ at $V{=}16$). The GPU benchmark times one batched reward evaluation after a warmup
call and averages five repeats. Its batch contains $BK$ worlds, with $B{=}128$. Serial program time
is a projection: unrounded measured mean CPU time per world multiplied by $BK$. Both benchmarks
exclude neural inference, orbit-score calculations and optimizer work. $V{=}12$ and $V{=}16$ are
timing probes; we do not report learning results at these sizes.

\begin{table*}[t]\centering\small

{\begin{tabular}{lccccc}
\hline
 & \shortstack{measured CPU} & \multicolumn{2}{c}{\shortstack{measured GPU reward\\(ms/update)}} & \multicolumn{2}{c}{\shortstack{projected serial reward\\(s/update)}} \\
$V$ & solve (ms/world) & \method{}-$K16$ & RLOO-$K256$ & \method{}-$K16$ & RLOO-$K256$ \\
\hline
$8$  & $0.5$  & $14.3$ & $14.3$ & $1.1$ & $17.4$ \\
$12$ & $13.4$ & $354$  & $398$  & $27$  & $438$ \\
$16$ & $292$  & $8118$ & OOM    & $597$ & $9556$ \\
\hline
\end{tabular}}
\normalsize
\caption{Hamiltonicity reward-evaluation timing. We measure per-world Python/NumPy CPU solve time and
batched PyTorch GPU reward time. Serial program time is projected as unrounded mean CPU solve time
$\times BK$. One update covers $B{=}128$ inputs and $BK$ worlds. OOM marks a batched run that raised a
RuntimeError, logged as OOM by the benchmark script.}
\label{tab:hamtime}
\end{table*}

\paragraph{has-a-repeat accuracy.} At $K\ge8$, the score-function estimators reach similar accuracy
despite the $S_{10}$ symmetry group. This control shows that a large group alone does not ensure a
learning benefit (main paper, experiments section). NeSyDM is bimodal,
escaping on some seeds and stalling at chance on others (Table~\ref{tab:hasrep}).

\begin{table*}[t]\centering\small

{\begin{tabular}{lcccc}
\hline
 & $K{=}4$ & $K{=}8$ & $K{=}16$ & $K{=}64$ \\
\hline
RLOO       & 0.81\sd{.22} & 0.96\sd{.02} & 0.96\sd{.00} & 0.97\sd{.00} \\
IndeCateR  & 0.94\sd{.12} & 0.97\sd{.00} & 0.97\sd{.00} & 0.96\sd{.02} \\
NeSyDM     & 0.70\sd{.22} & 0.73\sd{.22} & 0.71\sd{.23} & 0.82\sd{.22} \\
\method{}  & 0.94\sd{.04} & 0.97\sd{.01} & 0.97\sd{.00} & 0.97\sd{.01} \\
\hline
\end{tabular}}\normalsize
\caption{has-a-repeat (local task, tractable ceiling), $V{=}10$: mean test accuracy, $16$-seed
standard deviations after $\pm$. The score-function estimators reach similar accuracy at $K\ge8$. NeSyDM is bimodal (large standard deviations), escaping on some seeds
and stalling at chance on others, so it is unreliable where the others are reliable.}
\label{tab:hasrep}
\end{table*}

\paragraph{Boundary tasks.} On $3$-colorability and bipartiteness (both at the same $S_6$ as connectivity at
$V{=}6$) the tuned baselines catch up once $K$ is large enough, so \method{} only ties (Table~\ref{tab:bound}).

\begin{table*}[t]\centering\small

{\begin{tabular}{lcccccc}
\hline
$3$-colorability & $K8$ & $K16$ & $K32$ & $K64$ & $K128$ & $K256$ \\
\hline
RLOO & 0.62\sd{.20} & 0.85\sd{.20} & 0.97\sd{.01} & 0.97\sd{.00} & 0.97\sd{.00} & 0.97\sd{.00} \\
IndeCateR & 0.50\sd{.01} & 0.91\sd{.16} & 0.97\sd{.01} & 0.97\sd{.00} & 0.97\sd{.01} & 0.97\sd{.01} \\
\method{} & 0.82\sd{.21} & 0.89\sd{.17} & 0.97\sd{.01} & 0.94\sd{.10} & 0.97\sd{.01} & 0.97\sd{.00} \\
\hline
bipartiteness & $K8$ & $K16$ & $K32$ & $K64$ & $K128$ & $K256$ \\
\hline
RLOO & 0.65\sd{.23} & 0.74\sd{.24} & 0.92\sd{.16} & 0.95\sd{.12} & 0.95\sd{.12} & 0.98\sd{.00} \\
IndeCateR & 0.49\sd{.00} & 0.49\sd{.00} & 0.88\sd{.19} & 0.97\sd{.01} & 0.98\sd{.00} & 0.98\sd{.00} \\
\method{} & 0.88\sd{.19} & 0.89\sd{.19} & 0.94\sd{.12} & 0.98\sd{.00} & -- & -- \\
\hline
\end{tabular}}\normalsize
\caption{Boundary tasks where a tuned baseline catches up ($V{=}6$): mean test accuracy by $K$, $16$-seed standard deviations after $\pm$. The \method{} dip on $3$-colorability at $K{=}64$ ($0.94{\pm}.10$) is one
stalled seed among $16$, visible in the deviation. \method{} uses $M{=}64$ ($3$-colorability) and $M{=}32$
(bipartiteness).}
\label{tab:bound}
\end{table*}

\paragraph{Negative controls.} Table~\ref{tab:negctl} tabulates the negative controls the main paper
describes. \emph{Synthetic has-a-repeat} replaces MNIST with an easy per-value embedding ($n{=}4$ items,
$V\in\{20,50,100\}$ values, $8$ seeds): every method escapes on $8$ of $8$ seeds at every budget
$K{\ge}3$, so \method{} has no edge where perception is easy, even at a symmetry of $|G|{=}100!$.
\emph{Kandinsky} uses the RSBench scenes \citep{rsbench} at $K{=}16$ for $25$ epochs; RLOO and \method{} reach $1.00$
selected-epoch accuracy on both seeds run, and we did not run IndeCateR on this task. \emph{Visual
Sudoku} ($K{=}8$, $3$ seeds, $30$ epochs): every method reports test accuracy $0.513$, the majority
class, at every epoch.

\begin{table*}[t]\centering\small

{\begin{tabular}{lccccc}
\hline
 & synth $V{=}20$ & synth $V{=}50$ & synth $V{=}100$ & Kandinsky & Sudoku \\
\hline
RLOO & 0.99\sd{.01}\,{\small 8/8} & 0.94\sd{.01}\,{\small 8/8} & 0.91\sd{.01}\,{\small 8/8} & 1.00\,{\small 2/2} & 0.51\,{\small 0/3} \\
IndeCateR & 1.00\sd{.00}\,{\small 8/8} & 0.93\sd{.00}\,{\small 8/8} & 0.90\sd{.01}\,{\small 8/8} & -- & 0.51\,{\small 0/3} \\
\method{} & 0.98\sd{.01}\,{\small 8/8} & 0.93\sd{.01}\,{\small 8/8} & 0.91\sd{.01}\,{\small 8/8} & 1.00\,{\small 2/2} & 0.51\,{\small 0/3} \\
\hline
\end{tabular}}\normalsize
\caption{Negative controls: mean test accuracy at the selected epoch (standard deviations after $\pm$,
escape counts as fractions of the seeds run). Synthetic has-a-repeat at $K{=}16$ over $8$ seeds;
Kandinsky at $K{=}16$ over $2$ seeds (IndeCateR not run); Visual Sudoku at $K{=}8$ over $3$ seeds.}
\label{tab:negctl}
\end{table*}

\paragraph{Exact inference.} We measure DeepProbLog's \citep{deepproblog} SDD compilation against a $220$~GB memory cap and a
$30$-minute timeout on a $251$~GB machine. The compile cost is set by the program, not the network, so we
measure it with uniform concept priors (Table~\ref{tab:dpl}).

\begin{table*}[t]\centering\small

\begin{tabular}{lcccc}
\hline
vertices $V$ & 3 & 4 & 5 & \textbf{6 (task)} \\
\hline
time      & 0.25\,s & 200\,s & timeout & timeout \\
peak RAM  & 0.6\,GB & 10\,GB  & 159\,GB & \textbf{185\,GB} \\
outcome   & ok & ok & fail & \textbf{fail} \\
\hline
\end{tabular}\normalsize
\caption{DeepProbLog SDD compilation under a $220$~GB memory limit and $30$-minute timeout on a
$251$~GB machine. Compilation completes at $V=3,4$ and times out at the tested $V=5,6$,
using $159$ and $185$~GB respectively. This measures the tested compilation procedure and budget;
it does not establish infeasibility for every exact inference method.}
\label{tab:dpl}
\end{table*}

\section{Combinations with IndeCateR}
\label{sec:combinations}
We tested two combinations on $A=7$ terminal connectivity ($V=10$, $12$ edges, $K=64$) and
three-hop reachability ($V=6$, $7$ edges, $K=8$). Both use $M=64$ and three paired seeds; terminal connectivity uses the valid group $S_7\times S_3$.
The first combination averages complete IndeCateR surrogate gradients over relabeled $K$-world
batches. Each world receives its own relabeling; detached weights are proportional to the product
of the relabeled worlds' model probabilities. The $M$ candidate batches include the identity.
We compute the replacement-reward table once and permute its category axis for each candidate. The second minimizes half the implemented IndeCateR surrogate plus half the
implemented \method{} surrogate, with independent sampled worlds for the two components.

These follow-up runs used an NVIDIA RTX 4090; the equal-loss-average runs used NumPy~2.5. We retained the CNN, Adam, batch size $128$, $8000$ training examples and $4000$ examples each for
validation and test. Training runs for at most $1000$ epochs with patience $120$ and uses the
best-validation checkpoint. Both combinations inherit IndeCateR's learning rate: $10^{-4}$ for
terminal connectivity and $3\times10^{-4}$ for reachability. Standalone \method{} uses
$3\times10^{-4}$ on both tasks, so the connectivity comparison includes a learning-rate difference.
We did not tune the combinations separately. The IndeCateR implementation retains our
baseline's denominator floor instead of the official implementation's additive epsilon.

\begin{table*}[t]
\centering
{\begin{tabular}{lcc}
\toprule
Method & $A=7$ connectivity & $L=3$ reachability \\
\midrule
IndeCateR & $.9508\pm.0022$ & $.4987\pm.0008$ \\
\method{} & $.7820\pm.0652$ & $.9831\pm.0025$ \\
Orbit-conditioned IndeCateR & $.9482\pm.0066$ & $.5065\pm.0034$ \\
Equal loss average & $.6652\pm.0103$ & $.6691\pm.2178$ \\
\bottomrule
\end{tabular}}

\normalsize
\caption{Combination follow-up: test accuracy, mean and population standard deviation over three seeds (divisor three).
These matched controls differ from the paper's 16-seed studies.}
\label{tab:combinations}
\end{table*}
An additional eight-vertex connectivity run ($K=8,M=64$, nine edges) used the same full horizon
and three seeds. IndeCateR, \method{} and the orbit-conditioned combination scored
$.4905\pm.0022$, $.8093\pm.2272$ and $.4997\pm.0062$, respectively. Their learning rates were
$10^{-4}$, $10^{-3}$ and $10^{-4}$; the additive combination was not run. An earlier six-vertex
pilot used a shorter horizon (300 epochs, patience 80) so we exclude it from Table~\ref{tab:combinations}.
Neither combination exceeds the mean accuracy of the stronger standalone control in these settings.
This result does not rule out other combinations or tuned rates. Equal $K$ does not equalize
computation: the additive combination uses $15424$ and $680$ program entries per training instance
on $A=7$ connectivity and $L=3$ reachability, compared with IndeCateR's $15360$ and $672$ and \method{}'s $64$ and $8$.
The orbit-conditioned combination retains IndeCateR's entry count. These counts measure program
entries, not wall time; the additive runs also include extra diagnostic backward passes.

\section{Out-of-distribution evaluation}
\label{sec:ood-checks}
We evaluated frozen six- and ten-vertex connectivity checkpoints from all $16$ training seeds, without retraining or
selection on shifted outcomes. We compared \method{}, RLOO and IndeCateR at $K=16$, and the two
baselines at $K=256$. For $V=10$, \method{} uses $M=64$.

For image shifts, we applied Gaussian blur with standard deviations $0.5$ and $1.0$ pixels and
Gaussian pixel noise with standard deviations $0.05$ and $0.10$ on the $[0,1]$ scale. We clipped
noisy pixels before the original normalization. The methods share corruptions, graph instances and
labels across $4000$ test graphs. Clean hard predictions match the archived predictions exactly.
Table~\ref{tab:ood-images} reports the larger tested severity for each corruption.

\begin{table*}[t]
\centering
{\begin{tabular}{lrccc}
\toprule
Method & $K$ & Clean & Blur $1.0$ & Noise $.10$ \\
\midrule
\method{} &16&$93.98\pm.99$&$92.59\pm.95$&$93.61\pm.99$\\
RLOO &16&$50.55\pm.58$&$50.10\pm.01$&$50.36\pm.40$\\
IndeCateR &16&$50.27\pm.24$&$50.10\pm.00$&$50.11\pm.18$\\
RLOO &256&$77.56\pm21.79$&$76.34\pm21.00$&$77.28\pm21.58$\\
IndeCateR &256&$88.14\pm14.78$&$86.49\pm14.23$&$87.54\pm14.70$\\
\bottomrule
\end{tabular}}

\normalsize
\caption{Image shifts on ten-vertex connectivity: task accuracy (\%), mean and sample standard
 deviation over all 16 seeds.}
\label{tab:ood-images}
\end{table*}

For graph shifts, we changed the number of listed edges from the training value of $12$ to
$9$, $10$, $16$ and $20$. The original generator allows repeated edges, so listed edges and distinct
edges can differ. Each setting uses $4000$ new balanced graphs, including a fresh $12$-edge control.
The digit domain and graph-generation family remain fixed. Table~\ref{tab:ood-graphs} reports the
smallest and largest tested counts. This shift also changes query length.

\begin{table*}[t]
\centering
{\begin{tabular}{lrccc}
\toprule
Method &$K$&9 edges&12 (control)&20 edges\\
\midrule
\method{}&16&$89.67\pm1.73$&$94.00\pm.91$&$90.64\pm1.23$\\
RLOO&16&$50.06\pm.13$&$50.51\pm.51$&$50.93\pm.71$\\
IndeCateR&16&$50.01\pm.04$&$50.14\pm.23$&$50.29\pm.59$\\
RLOO&256&$74.36\pm19.48$&$77.45\pm21.76$&$75.34\pm19.57$\\
IndeCateR&256&$83.99\pm13.32$&$88.08\pm14.81$&$84.87\pm13.43$\\
\bottomrule
\end{tabular}}

\normalsize
\caption{Edge-count shifts on ten-vertex connectivity: task accuracy (\%), mean and sample standard
 deviation over all 16 seeds. The control differs from the archived test set.}
\label{tab:ood-graphs}
\end{table*}
\method{} loses $1.39$ percentage points under the larger blur and $0.37$ under the larger noise.
The losses at $9$ and $20$ edges are $4.33$ and $3.36$ points relative to the fresh control.
The $K=256$ baselines also have modest drops: at nine edges, RLOO loses $3.09$ points and
IndeCateR $4.09$ relative to the fresh control. The six-vertex check uses $M=32$ and shifts
from seven edges to $5,6,9,10$. Its $K=256$ baselines exceed \method{} at $K=16$ throughout
the tested conditions; \method{} scores $92.62\%$ clean, $92.01\%$ under blur $1.0$, and
$92.37\%$ under noise $.10$. These checks describe stability under the specified shifts,
without establishing that \method{} is less sensitive to these shifts than the baselines. Near-chance clean accuracy limits the
interpretation of the ten-vertex $K=16$ baseline changes. The checks do not establish arbitrary out-of-distribution
generalization or recovery of the intended concepts.

\section{RLOO training update}
\label{app:trainingupdate}
Algorithm~\ref{alg:orbitaloss} specifies the task loss used by \method{}. The task evaluator
$\varphi$ maps a concept assignment to its label. We sample worlds from the original model
probabilities and use one identity-anchored relabeling pool for the whole minibatch.

\begin{algorithm}[t]
\caption{\method{} RLOO/NLL task loss}
\label{alg:orbitaloss}
\begin{algorithmic}[1]
\REQUIRE Minibatch $\{(x_i,y_i)\}_{i=1}^B$, model $p_\theta$, task evaluator $\varphi$, $K\ge2$,
$M\ge1$, reward-preserving group $G$
\STATE Predict concept probabilities for each input.
\STATE For each input, sample $K$ independent worlds from its original model probabilities.
\STATE Draw one shared pool: $g_1$ is the identity; draw $g_2,\ldots,g_M$ independently and uniformly
from $G$, with replacement.
\FOR{each input $(x_i,y_i)$}
\STATE Set $r_k=\mathbf{1}[\varphi(w^{(k)})=y_i]$ for each sampled world $k$.
\STATE Set $\bar r=K^{-1}\sum_{k=1}^K r_k$.
\FOR{each sampled world $k$}
\STATE Set $v^{km}=g_m\cdot w^{(k)}$ for $m=1,\ldots,M$.
\STATE Compute each relabeled log belief:
\STATE $\displaystyle u_{km}=\sum_j\log\max\{p_\theta(v^{km}_j\mid x_{ij}),10^{-12}\}$.
\STATE Set $\alpha_{km}=\mathrm{softmax}_m(u_{k1},\ldots,u_{kM})$, over the $M$ relabelings.
\STATE Set $S_k=\sum_{m=1}^M\mathrm{sg}(\alpha_{km})u_{km}$.
\ENDFOR
\STATE $\displaystyle a=\frac{1}{K-1}\sum_{k=1}^K(r_k-\bar r)S_k$.
\STATE $\widehat P=\mathrm{sg}(\bar r-a)+a$.
\STATE $\mathcal L_i=-\log\max\{\widehat P,10^{-8}\}$.
\ENDFOR
\RETURN $B^{-1}\sum_{i=1}^B\mathcal L_i$.
\end{algorithmic}
\end{algorithm}

Here $\mathrm{sg}$ preserves a quantity's value and blocks its derivative. During differentiation,
we hold sampled worlds, relabelings, rewards, $\bar r$ and normalized orbit weights fixed;
derivatives pass through the relabeled log beliefs. We floor selected concept probabilities before
taking logarithms, without renormalization. The scalar $S_k$ has the weighted score as its derivative.
If $b_{-k}$ is the mean of the other $K-1$ rewards, then
$(r_k-b_{-k})/K=(r_k-\bar r)/(K-1)$, which gives the leave-one-out coefficient.
By construction, $\widehat P$ has value $\bar r$ and its derivative comes from $a$.

Inputs whose $K$ rewards are all zero or all one contribute zero task-loss gradient and remain in
the minibatch average. We add optional entropy regularization separately. At $M=1$, the pool contains
only the identity and gives the vanilla RLOO task loss; the code also selects vanilla RLOO through
its $M=0$ branch, with the same concept floor.

Active concept floors can change the orbit weights and score derivatives while we still sample
worlds from the original probabilities. The orbit-score guarantees for exact probabilities, including the finite-$M$
bound, assume these floors are inactive. The label floor is separate: at the reported budgets
$K\le256$, each positive mean reward exceeds $10^{-8}$, so this floor only handles zero-success
inputs. These numerical safeguards do not establish finite-$K$ NLL unbiasedness.

\section{Training success in an equality model}
\label{app:trainingadvantage}
We give a proof-of-concept connection between orbit averaging and training success in a small equality
model. The result concerns exact averaging, $K=2$ and scalar SGD.

\paragraph{Model and sampling.}
Write $\sigma(t)=\exp(t)/(1+\exp(t))$. The input space has four equally likely types
$(y,b)\in\{0,1\}^2$, where $y$ and $b$ are binary input features and the observed equality label is $y$.
The label feature is part of this constructed task's input. For a fixed offset $c>0$ and one trainable
scalar $z$, the first Bernoulli concept has logit $z+bc$. The second has logit $z-bc$ when $y=1$ and
its negative when $y=0$. The concepts are independent given the input. The symbolic label is whether
the two concept bits are equal. The reward is $1$ when this label matches $y$.

The simultaneous bit flip $(a_1,a_2)\mapsto(1-a_1,1-a_2)$ preserves the reward; the group consists of
the identity and this flip. Define
\[
\begin{array}{l}
u_b(z)=\sigma(z+bc),\qquad v_b(z)=\sigma(z-bc),\\
p_b(z)=u_b(z)v_b(z)+(1-u_b(z))(1-v_b(z)).
\end{array}
\]
The exact model probability of equality is $p_b(z)$ for $y=1$ and $1-p_b(z)$ for $y=0$. Predict equality
if this probability is strictly greater than $1/2$, and inequality otherwise. Let $\mathrm{Acc}(z)$ be
the fraction of correct predictions over the four input types. For $0<z<c$, $\mathrm{Acc}(z)=1/2$;
for $z>c$, $\mathrm{Acc}(z)=1$. The prediction rule also defines accuracy at the boundary and at zero or
negative $z$.

Each update draws one input uniformly and $K=2$ independent worlds from its current model distribution.
We apply ordinary scalar SGD with fixed step size $\eta$ and the RLOO/NLL task-gradient construction in
Algorithm~\ref{alg:orbitaloss}, with zero gradient when both sampled rewards agree, no entropy
regularization and inactive probability floors. We compare vanilla scores with exact probability-weighted
orbit scores over both group elements. Both procedures start at $z_0$ and recompute sampling probabilities
after every update. Neither procedure stops when its accuracy first exceeds $70\%$.

\paragraph{Theorem (eventual training advantage).}
Assume $0<\eta<z_0<c$ and $\exp(c)\le2$. There exists a finite integer $T_0$ such that, for every
$T\ge T_0$,
\[
\Pr\!\left[\mathrm{Acc}(Z_T^{\mathrm{orbit}})>0.7\right]
>\Pr\!\left[\mathrm{Acc}(Z_T^{\mathrm{vanilla}})>0.7\right].
\]
The probability includes fresh input and world draws at every update and evaluates accuracy at the
final update $T$ without early stopping. The result applies to the specified scalar model with exact
averaging, $K=2$ and SGD. The Lean theorem \texttt{example\_setup} verifies the assumptions at
$z_0=0.5$, $c=0.65$ and $\eta=0.1$.

\paragraph{Proof.}
Complement the second latent bit for inequality-label inputs. This coordinate change preserves world
probabilities and converts a matching-label world into an equal-bit world. For inequality-label inputs,
the second bit has logit $-(z-bc)$; its log-probability derivative is
$(1-a_2)-\sigma(z-bc)$. Therefore, writing $\widetilde a_2$ for the second bit in canonical coordinates,
the scalar raw score is $a_1+\widetilde a_2-u_b-v_b$. Exact orbit averaging gives one common score
for the two equal-bit worlds and another for the two unequal-bit worlds.

Let
\[
\begin{array}{l}
h(z)=\sigma(2z),\qquad d(z)=2h(z)-1,\\
\rho(z)=\frac12\displaystyle\sum_{b=0}^1 2p_b(z)(1-p_b(z)).
\end{array}
\]
For $K=2$, the RLOO/NLL coefficients are $-1$ for the successful world and $+1$ for the unsuccessful
world on a mixed-reward pair; both coefficients are zero when rewards agree. The mixed-pair loss
gradient is therefore the unsuccessful score minus the successful score. With raw canonical scores,
this is $-1$ if the successful world is $(1,1)$ and $+1$ if it is $(0,0)$; exact orbit scores give
$-d(z)$. Conditional on success, the probability of $(1,1)$ is
$u_b(z)v_b(z)/p_b(z)=h(z)$, independent of $b$.

When sampled rewards agree, neither update moves. When they differ, vanilla moves by $+\eta$ with
conditional probability $h(z)$ and by $-\eta$ otherwise; exact averaging moves by $\eta d(z)$.
The unconditional transition probabilities are therefore
\[
\begin{array}{c|c|c}
 & \textnormal{next state} & \textnormal{probability}\\ \hline
\textnormal{vanilla} & z & 1-\rho(z)\\
 & z+\eta & \rho(z)h(z)\\
 & z-\eta & \rho(z)(1-h(z))\\ \hline
\textnormal{exact orbit} & z & 1-\rho(z)\\
 & z+\eta d(z) & \rho(z).
\end{array}
\]
At each $z>0$, both updates have mean movement $\eta\rho(z)d(z)$, while the vanilla movement variance
exceeds the exact-orbit movement variance by $\eta^2\rho(z)(1-d(z)^2)>0$.

For $0\le z\le c$ and $\exp(c)\le2$, $\sigma(z-bc)$ lies between $1/3$ and $2/3$. Since $p_b$ is a
convex combination of this probability and its complement, $p_b$ also lies in that interval.
Consequently $4/9\le\rho(z)\le1/2$ and $h(z)\le4/5$. Moreover, $d$ is increasing and $d(z)>0$ for
$z>0$. Define the nonzero exact-move path by
\[
x_0=z_0,\qquad x_{j+1}=x_j+\eta d(x_j).
\]
Induction gives $x_j\ge z_0$ and $x_j\ge z_0+j\eta d(z_0)$. Therefore the first integer $L$ with
$x_L>c$ is finite, and $L\ge1$ because $z_0<c$. After crossing $c$, this trajectory stays above $c$.

By minimality of $L$, $z_0\le x_j\le c$ for $j<L$. Let $F_o(T,x_j)$ be the probability that exact
averaging has accuracy at most $0.7$ after $T$ more updates from $x_j$. For $j\ge L$, $F_o(T,x_j)=0$
because every later exact iterate stays above $c$. The transition law gives
\[
\begin{array}{l}
F_o(T+1,x_j)=(1-\rho(x_j))F_o(T,x_j)\\
\hfill{}+\rho(x_j)F_o(T,x_{j+1}).
\end{array}
\]
Induction on $T$ yields $F_o(T,x_j)\le16^{L-j}(7/12)^T$ for $j<L$. At $T=0$, the failure indicator
is at most $1\le16^{L-j}$. For the induction step, bound the next-state term by one sixteenth of the
current prefactor. The resulting coefficient is $1-15\rho(x_j)/16\le7/12$ because
$\rho(x_j)\ge4/9$. Consequently
\[
F_o(T,z_0)\le16^L(7/12)^T.
\]

For vanilla, consider only trajectories that stay in the two states $z_0$ and $z_0-\eta$. Both states
have accuracy $1/2$ because $0<\eta<z_0<c$. At $z_0$, the probability of staying in this pair on the
next update is $1-\rho(z_0)h(z_0)\ge3/5$. At $z_0-\eta$, it is
$1-\rho(z_0-\eta)(1-h(z_0-\eta))\ge3/4$, using $h(z_0-\eta)\ge1/2$ and $\rho\le1/2$.
Therefore the vanilla final-failure probability obeys
\[
F_v(T,z_0)\ge(3/5)^T.
\]
Finally, $7/12<3/5$. For all sufficiently large $T$,
$16^L(7/12)^T<(3/5)^T$, so $F_o(T,z_0)<F_v(T,z_0)$. Subtracting both probabilities from $1$ proves
the theorem. The Lean proof uses the conservative sufficient condition $T>35\cdot16^L$.
\hfill\rule{0.45em}{0.45em}

\paragraph{Interpretation and certificate scope.}
Exact averaging replaces forward/backward moves by a smaller positive move on mixed-reward updates in
this model. After every sufficiently large number of updates, it has a higher probability of exceeding
$70\%$ task accuracy than vanilla RLOO. The comparison follows the two changing trajectories and evaluates
their final task accuracy. A general implication from variance reduction to faster convergence or better
escape remains open. The \texttt{OrbitEscape.training\_advantage} theorem in
\texttt{OrbitEscapeTraining.lean}, with its imported model and dynamics, formalizes this result over $\mathbb{R}$, separately from the scalar moment certificates over $\mathbb{Q}$ for Propositions~1--3 and the reward-count
certificate for Proposition~4.

\section{Finite-$M$ orbit-score approximation}
\label{app:finiteM}
Fix an input $x$, model parameters $\theta$, and one orbit $\mathcal{C}=\{w_1,\dots,w_N\}$ of a finite
group $G$. The orbit contains $N$ distinct assignments. Define $q_i=p_\theta(w_i\mid x)>0$,
$p_i=q_i/\sum_j q_j$, and $s_i=\nabla_\theta\log p_\theta(w_i\mid x)$, the original model score.
The within-orbit normalization defines the sampling probabilities $p_i$; it does not change the scores
to derivatives of $\log p_i$. Let
\[
\mu=\sum_i p_i s_i,\qquad v=\sum_i p_i\|s_i-\mu\|^2,
\]
where $\mu$ is the exact orbit score and $v$ is the within-orbit score variance, measured by the trace of
the covariance. Define
\[
A=N\sum_i p_i^2\|s_i-\mu\|^2,\qquad B=N\sum_i p_i^2,
\]
and $R=\max_i\|s_i-\mu\|$. These quantities measure probability-weighted score spread, probability
concentration and maximum score deviation, respectively.

\paragraph{Sampling law and bound.} Draw an anchor $W$ from $p_i$, retain it as the identity relabeling,
and apply $M-1$ independent uniform draws from $G$, with replacement, for any integer $M\ge1$. The action
need not be free: each distinct orbit assignment has the same number of preimages under uniform group
sampling, equal to the stabilizer size. The additional relabeled assignments are therefore independent
uniform draws from $\mathcal{C}$ conditional on the anchor. Form $\widehat{s}_M$ with the same model
probabilities as weights, as in the main paper. Then
\begin{equation}
\mathbf{E}\|\widehat{s}_M-\mu\|^2
\le\min\left\{v,\frac{2A+2R^2(B-1)}{M}\right\}.
\label{eq:finiteMfull}
\end{equation}
The expectation averages both the model-drawn anchor and the group transformations. Orbit size enters
through $A$ and $B$, jointly with score spread and probability concentration. The result concerns exact
positive probabilities at fixed $x$ and $\theta$; it does not cover active numerical clipping, the full
finite-$K$ NLL update or optimization outcomes.

\paragraph{Proof.} Let $U$ be uniform on the $N$ distinct orbit assignments and define
$z_i=Np_i$, $\delta_i=s_i-\mu$ and $a_i=z_i\delta_i$. Then
\[
\mathbf{E}_U z=1,\quad \mathbf{E}_U a=0,\quad
\mathbf{E}_U z^2=B,\quad \mathbf{E}_U\|a\|^2=A.
\]
Randomly place the anchor among the $M$ tuple positions. This leaves $\widehat{s}_M$ unchanged because
the weighted average is symmetric in its arguments. Relative to $M$ independent uniform orbit draws,
the resulting tuple has probability density $D/M$, where $D=\sum_{j=1}^M z_j$. Given this tuple, the
probability that position $j$ was the anchor is $z_j/D$, so $\widehat{s}_M$ is the conditional mean of
the anchor score. Consequently, $\mathbf{E}\widehat{s}_M=\mu$ and conditional-mean contraction gives
$\mathbf{E}\|\widehat{s}_M-\mu\|^2\le v$.

For the rate, let $T=\sum_{j=1}^M a_j$. The tuple-density identity gives
\[
\mathbf{E}\|\widehat{s}_M-\mu\|^2
=\frac{1}{M}\mathbf{E}_{U^M}\frac{\|T\|^2}{D}.
\]
On $D\ge M/2$, this contribution is at most $2A/M$, because
$\mathbf{E}_{U^M}\|T\|^2=MA$. On $D<M/2$, the squared error is at most $R^2$, because the estimate
is a convex combination of the scores. Under the anchor law, this event has probability at most half
its probability under $U^M$, since its density $D/M$ is less than $1/2$. Under $U^M$, $D$ has mean $M$
and variance $M(B-1)$, so Chebyshev's inequality bounds that probability by $4(B-1)/M$. This gives a
contribution at most $2R^2(B-1)/M$. Adding both contributions and the contraction bound proves
Equation~\ref{eq:finiteMfull}.\hfill\rule{0.45em}{0.45em}

\paragraph{Bias and variance.} Conditional on a fixed original world, the sampled score can be biased
(Figure~\ref{fig:biasM}). Within a fixed orbit, under the sampling law used in the proof, averaging over
the model-drawn anchor preserves the mean: $\mathbf{E}\widehat{s}_M=\mu$.
Equation~\ref{eq:finiteMfull} therefore bounds the total variance of $\widehat{s}_M$. Equivalently,
it bounds the fixed-world squared bias plus conditional variance, averaged over model-drawn anchors.
These statements concern $\widehat{s}_M$ computed with exact positive model probabilities;
finite-$K$ likelihood normalization and active probability floors are separate from this guarantee.

\paragraph{Lean certificate.} The \texttt{group\_anchored\_rate} theorem in
\texttt{OrbitConcentration.lean} verifies Equation~\ref{eq:finiteMfull} for finite-dimensional vector scores over $\mathbb{R}$, including the model-drawn anchor, repeated draws and stabilizers. This certificate is separate
from the scalar moment certificates over $\mathbb{Q}$ for Propositions~1--3 and the reward-count certificate for
Proposition~4. Its proofs are \texttt{sorry}-free;
the axiom audit reports only \texttt{propext}, \texttt{Classical.choice} and \texttt{Quot.sound}.

\end{document}